\documentclass[11pt,a4paper]{article}
\newcommand{\ReportTitle}{RoboTouch: Benchmarking the Robustness of Visuo-Tactile Manipulation under Tactile Observation Failures}
\newcommand{\ReportDate}{December 2026}
\newcommand{\ReportNames}{Lei Yang, Ziyang Liu, Ziying Song, Lei Ye, Jiangtao Su, Zhuoran Xu, Jian Jin, Zhengxian Chen, Shaoqing Xu, Yulu Gao, Haibao Yu, Yuanpei Chen}
\newcommand{\RTA}[2]{\mbox{#1\textsuperscript{#2}}}
\newcommand{\ReportByline}{%
  \RTA{Lei Yang}{1}, \RTA{Ziyang Liu}{2}, \RTA{Ziying Song}{1,\textdagger}, \RTA{Lei Ye}{1},
  \RTA{Jiangtao Su}{1}, \RTA{Zhuoran Xu}{3,\textdagger}, \RTA{Jian Jin}{4},\\
  \RTA{Zhengxian Chen}{2}, \RTA{Shaoqing Xu}{5}, \RTA{Yulu Gao}{6},
  \RTA{Haibao Yu}{7}, \RTA{Yuanpei Chen}{3}}
\newcommand{\RTO}[2]{\mbox{\textsuperscript{#1}#2}}
\newcommand{\ReportInstitutions}{%
  \RTO{1}{Nanyang Technological University}\quad \RTO{2}{Tsinghua University}\quad \RTO{3}{PsiBot}\\
  \RTO{4}{China Academy of Information and Communications Technology}\quad \RTO{5}{University of Macau}\\
  \RTO{6}{Beihang University}\quad \RTO{7}{University of Hong Kong}\qquad
  \mbox{\textsuperscript{\textdagger}\,Co-corresponding authors}}

\usepackage[left=23mm,right=23mm,top=17mm,bottom=18mm,headheight=14pt,headsep=10pt]{geometry}
\usepackage[T1]{fontenc}
\usepackage{mathptmx}
\usepackage[scaled=0.94]{helvet}
\usepackage{inconsolata}
\usepackage[numbers,square,sort&compress]{natbib}

\usepackage{amsmath,amssymb,bm,graphicx,float,booktabs,array,tabularx,multirow}
\usepackage{microtype,enumitem,placeins,xspace,titlesec,fancyhdr,ragged2e,needspace}
\usepackage[table]{xcolor}
\usepackage[skins,breakable]{tcolorbox}
\usepackage{caption,url}
\usepackage[breaklinks,bookmarksopen=false]{hyperref}
\newcommand{\ReportTable}[2]{%
  \linespread{1}\fontsize{9}{10.5}\selectfont
  \setlength{\tabcolsep}{#1pt}%
  \renewcommand{\arraystretch}{#2}%
  \setlength{\aboverulesep}{2pt}%
  \setlength{\belowrulesep}{2.3pt}%
  \setlength{\heavyrulewidth}{.65pt}%
  \setlength{\lightrulewidth}{.32pt}%
  \setlength{\cmidrulewidth}{.25pt}}

\setlist[itemize]{leftmargin=1.5em,topsep=4pt,itemsep=2pt,parsep=0pt}
\definecolor{reportbackground}{HTML}{F3F0F8}
\definecolor{reportink}{HTML}{000000}
\definecolor{reportblue}{HTML}{62438D}
\definecolor{reportmuted}{HTML}{776A87}
\hypersetup{colorlinks=true,urlcolor=reportblue,citecolor=reportblue,linkcolor=reportblue,
  pdftitle={\ReportTitle},pdfauthor={\ReportNames},pdfsubject={Technical Report},
  pdfkeywords={tactile sensing, visuo-tactile manipulation, sensor failures, robustness benchmarks}}
\titleformat{\section}{\fontsize{13.5}{16}\selectfont\bfseries}{\thesection}{0.8em}{}
\titleformat{\subsection}{\fontsize{11.8}{14}\selectfont\bfseries}{\thesubsection}{0.8em}{}
\titleformat{\subsubsection}{\normalsize\bfseries}{\thesubsubsection}{0.8em}{}
\titleformat{\paragraph}[runin]{\normalsize\bfseries}{}{0pt}{}
\titlespacing*{\section}{0pt}{13pt}{5pt}
\titlespacing*{\subsection}{0pt}{10pt}{4pt}
\titlespacing*{\subsubsection}{0pt}{10pt}{4pt}
\titlespacing*{\paragraph}{0pt}{5pt}{0.6em}
\newcommand{\runningtitle}{Technical Report}
\fancypagestyle{reportfirst}{
  \fancyhf{}
  \fancyfoot[C]{\fontsize{9}{11}\selectfont\color{reportmuted}\thepage}

}
\newtcolorbox{reportfront}{
  enhanced,frame hidden,colback=reportbackground,coltext=reportink,
  arc=9pt,boxrule=0pt,boxsep=0pt,
  left=14pt,right=14pt,top=14pt,bottom=13pt,
  before skip=0pt,after skip=0pt
}

\newcommand{\method}{RoboTouch\xspace}

\newcommand{\yes}{\ensuremath{\checkmark}}
\definecolor{rtdrop}{HTML}{E0605A}
\definecolor{rtdimA}{HTML}{0878EA}
\definecolor{rtdimF}{HTML}{7963B8}
\definecolor{rtdimT}{HTML}{D47B21}
\definecolor{rtdimC}{HTML}{238778}

\definecolor{rtact}{HTML}{4C6A92}
\definecolor{rtftp}{HTML}{D47B21}
\definecolor{rttwam}{HTML}{238778}
\definecolor{rtvtla}{HTML}{8B3FC7}

\begin{document}
\thispagestyle{reportfirst}
\begin{reportfront}
{\sffamily\fontsize{8}{10}\selectfont\color{reportmuted}
\MakeUppercase{Technical Report}\hfill \ReportDate\par}
\vspace{7pt}
{\sffamily\bfseries\fontsize{21.5}{24}\selectfont\raggedright\color{reportblue}
RoboTouch: Benchmarking the\\
Robustness of Visuo-Tactile Manipulation\\
under Tactile Observation Failures\par}
\vspace{6pt}
{\sffamily\bfseries\fontsize{9.5}{11.5}\selectfont\raggedright
\ReportByline\par}
\vspace{3pt}
{\fontsize{8.5}{10.5}\selectfont\raggedright\ReportInstitutions\par}
\vspace{9pt}
{\fontsize{10.5}{12.7}\selectfont\justifying\setlength{\parindent}{0pt}
Tactile sensing is essential for precise robotic manipulation, and vision-tactile models have recently made substantial progress on contact-rich tasks. However, tactile sensors operate at the physical contact interface and are prone to wear, contamination, signal delays, and channel misassignment, which often produce no obviously abnormal signals. Existing benchmarks primarily focus on performance under ideal tactile conditions, leaving robustness to tactile failures insufficiently explored. To this end, we introduce \textbf{\method{}}, a tactile robustness benchmark for vision-tactile manipulation. Grounded in real sensing and deployment failure mechanisms, \method{} defines 14 controlled tactile observation faults spanning four dimensions: \textbf{Observation Availability}, \textbf{Signal Fidelity}, \textbf{Temporal Integrity}, and \textbf{Contextual Consistency}. The faults are injected into the model's tactile input without altering the physical task, and four representative vision-tactile models of different types are evaluated in closed loop under a unified protocol. Across eight manipulation tasks and 406 model--task--fault conditions, tactile faults reduce average success by 8.5--41.2\% in relative terms and reveal three key observations: (1) unreliable touch may no longer be beneficial, as two models fall below their no-tactile baselines under faults; (2) sensitivity to fault types varies substantially across models, with the most harmful fault ranging from stream absence to signal saturation to stale frames; (3) degradation concentrates in specific tasks, with one model losing 43\% of its success on a lifting task but only 2\% on an insertion task. Evaluation under ideal tactile conditions alone therefore cannot reflect model reliability. We hope \method{} will facilitate the development and evaluation of robust vision-tactile models.\par
\vspace{4pt}
{\sffamily\fontsize{9}{11}\selectfont
\noindent\makebox[\linewidth][s]{%
  \textbf{Project page}\enspace\href{https://yanglei18.github.io/RoboTouch-Project/}{yanglei18.github.io/RoboTouch-Project/}%
  \hfill
  \textbf{Code}\enspace\href{https://github.com/yanglei18/RoboTouch}{github.com/yanglei18/RoboTouch}}%
\par}
\par}
\end{reportfront}

\linespread{0.97}\selectfont
\section{Introduction}
\label{sec:introduction}

Vision-tactile manipulation combines visual scene understanding with local contact sensing to accomplish precise robotic tasks such as grasping and insertion. Recent work has advanced on four fronts: tactile sensors and simulation platforms~\citep{yuan2017gelsight,lambeta2020digit,wang2022tacto,si2022taxim,akinola2025tacsl,chen2026univtacunifiedsimulationplatform}, cross-sensor tactile representations~\citep{higuera2025sparsh,zhao2025transferabletactiletransformers,feng2025anytouch,yang2024unitouch}, vision-tactile manipulation policies~\citep{calandra2018more,lee2019makingsense,huang20253dvitac,xue2025reactivediffusionpolicy,yuan2026ftp1generalistfoundationtactile}, and world models and vision--language--action models that incorporate touch~\citep{zhang2026contactworldmattersvisiontactileworld,lou2026dreamtacunifiedtactileworld,huang2026vitacworldscalingvisuotactileworld,neoteaiteam2026n0twamscalingtactilenativeworldaction,huang2025tactilevla,zhang2025vtla,ye2026learningfeelfuturedreamtacvla,neoteaiteam2026n0vtla}. As touch becomes a core input on which these models base their decisions, the reliability of tactile signals is critical to their real-world deployment.

Unlike cameras that observe the scene from a distance, tactile sensors operate at the physical interaction interface, where repeated contact places high demands on durability and signal quality~\citep{donlon2018gelslim}. Prior studies show that repeated grasping wears the sensing surface and dims its illumination~\citep{donlon2018gelslim}, that particles trapped at the sensing interface distort the observed contact geometry~\citep{patel2021diggerfinger}, and that synchronization errors in multi-sensor acquisition disturb grasp-force control~\citep{wang2024largescale}. A failed sensor can also return valid-looking values~\citep{lee2020detectrejectcorrect}. In tactile manipulation, a stale contact image or a signal assigned to the wrong finger is plausible in isolation yet inconsistent with the current interaction, and a controller acting on it may keep closing a gripper that already holds the object.

However, existing vision-tactile benchmarks mainly evaluate models under ideal tactile conditions. As shown in Table~\ref{tab:comparison}, VTDexManip includes a single Gaussian tactile-noise study~\citep{liu2025vtdexmanip}. ManiFeel, UniVTAC, and SoftVTBench include no tactile faults~\citep{luu2025manifeel,chen2026univtacunifiedsimulationplatform,jing2026softvtbench}. Corruption robustness benchmarks in image recognition and autonomous-driving perception evaluate models on fixed corrupted datasets~\citep{hendrycks2019benchmarkingneuralnetworkrobustness,dong2023benchmarking3dcorruptions}.

\clearpage
\begin{figure}[H]
  \centering
  \includegraphics[width=\textwidth]{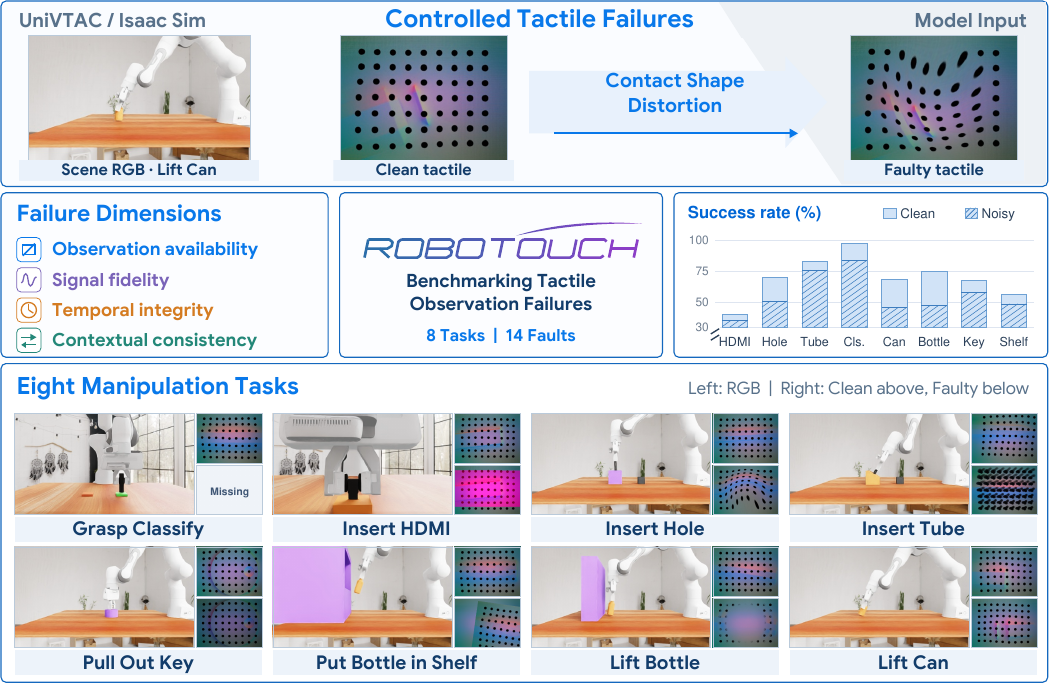}
  \caption{\textbf{Overview of \method{}.} Existing benchmarks evaluate vision-tactile models mainly under ideal tactile conditions, whereas \method{} evaluates them when touch becomes unreliable. A controlled fault alters the tactile image before it reaches the model, while the physical task remains unchanged (top). The 14 faults span four failure dimensions (middle left) and are evaluated on eight manipulation tasks, each shown with its scene and clean and faulty tactile images (bottom). Under these faults, success drops on all eight tasks (bars).}
  \label{fig:operator_inventory}
\end{figure}

In tactile manipulation, the effect of a fault depends on contact and action. The same delay may matter little during free motion but disrupt control at contact onset, and a fault-induced action changes subsequent states and observations, so that its effect propagates through the closed loop. Tactile robustness therefore needs to be evaluated in closed-loop manipulation, across fault types and tasks.

We introduce \method, a tactile robustness benchmark for vision-tactile manipulation (Figure~\ref{fig:operator_inventory}). Starting from the failure and degradation modes documented for vision-based tactile sensors, represented by the GelSight family~\citep{donlon2018gelslim,lambeta2020digit,davis2025polyurethane,patel2021diggerfinger,wang2024largescale,funk2024evetac}, we define 14 controlled faults and group them by the observation property they violate into four dimensions: \emph{observation availability}, \emph{signal fidelity}, \emph{temporal integrity}, and \emph{contextual consistency} (Section~\ref{sec:formulation}). The faults are applied to the model's tactile input at test time, without altering the physical task, and models are evaluated in closed loop on the eight manipulation tasks of UniVTAC~\citep{chen2026univtacunifiedsimulationplatform}.

\Needspace{3\baselineskip}
We evaluate four representative vision-tactile models of different types: the imitation learning policy ACT~\citep{zhao2023act}, the tactile foundation policy FTP-1~\citep{yuan2026ftp1generalistfoundationtactile}, the world--action model $N_0$-TWAM~\citep{neoteaiteam2026n0twamscalingtactilenativeworldaction}, and the vision--tactile--language--action model $N_0$-VTLA~\citep{neoteaiteam2026n0vtla}, covering 406 model--task--fault conditions. Tactile faults reduce the average success rate of these models by 8.5--41.2\% in relative terms, and the results reveal three key observations. First, unreliable touch may no longer be beneficial: under faults, ACT and FTP-1 average 28.2\% and 48.7\% success, below their no-tactile baselines of 30.9\% and 57.0\% (Figure~\ref{fig:no_tactile_comparison}). Second, sensitivity to fault types differs across models: the most harmful fault is Stream Absence for ACT and $N_0$-TWAM (relative drops of 84\% and 26\%), High-Load Saturation for FTP-1 (52\%), and Sample and Hold for $N_0$-VTLA (14\%). Third, performance degradation concentrates in specific tasks: for example, the success rate of $N_0$-TWAM drops by 43\% in relative terms on Lift Can but by only 2\% on Insert Tube. These results indicate that evaluation under ideal tactile conditions alone cannot reflect model reliability.

\clearpage
\begingroup
\setlength{\intextsep}{8pt}
\begin{table}[H]
  \centering
  \caption{\textbf{Comparison of \method{} with existing vision-tactile manipulation benchmarks.}
  The benchmarks are comparable in sensing scope: all combine vision and touch, and most build on GelSight sensors. They differ in evaluation coverage: existing benchmarks evaluate under ideal tactile conditions, with at most one tactile noise type, whereas \method{} covers 14 fault types and is the only one dedicated to tactile robustness. V/T denote the vision/touch modalities; -- indicates none or not applicable.}
  \label{tab:comparison}
  \ReportTable{2.45}{1.1}
  \begin{tabularx}{\linewidth}{lcc>{\raggedright\arraybackslash}Xcccc}
    \toprule
    \multirow{2}{*}[-5pt]{\textbf{Benchmark}}
    & \multicolumn{3}{c}{\textbf{Sensing scope}}
    & \multicolumn{4}{c}{\textbf{Evaluation coverage}} \\
    \cmidrule(lr){2-4}\cmidrule(lr){5-8}
    & Modalities
    & \shortstack{\# Sensor\\models}
    & Tactile sensor models
    & \shortstack{\# Tasks}
    & \shortstack{\# Fault\\types}
    & \shortstack{Tactile\\robustness focus}
    & \shortstack{Closed\\loop} \\
    \midrule
    VTDexManip~\citep{liu2025vtdexmanip} & V+T & -- & Simulated force sensors (binary) & 6 & 1 & -- & \yes \\
    ManiFeel~\citep{luu2025manifeel} & V+T & 1 & GelSight R1.5 & 9 & -- & -- & \yes \\
    UniVTAC~\citep{chen2026univtacunifiedsimulationplatform} & V+T & 1 & GelSight Mini & 8 & -- & -- & \yes \\
    SoftVTBench~\citep{jing2026softvtbench} & V+T & 1 & GelSight Mini & 40 & -- & -- & \yes \\
    \midrule
    \rowcolor[HTML]{EAF2FB}
    \textbf{\method} & \textbf{V+T} & \textbf{1} & \textbf{GelSight Mini} & \textbf{8} & \textbf{14} & \yes & \yes \\
    \bottomrule
  \end{tabularx}
\end{table}
\endgroup

Our contributions are threefold:
\begin{itemize}[topsep=2pt,itemsep=1pt]
    \item We establish a \textbf{taxonomy of tactile failures} that organizes \textbf{14 faults into four dimensions}, grounded in the degradation mechanisms documented for vision-based tactile sensors.
    \item We build \method, a \textbf{tactile robustness benchmark} that applies the faults to the model's tactile input in closed-loop manipulation and measures \textbf{average and worst-case degradation}.
    \item We conduct \textbf{extensive experiments} on four representative vision-tactile models over 406 conditions and reveal \textbf{three key observations}: unreliable touch may no longer be beneficial, sensitivity to fault types differs across models, and degradation concentrates in specific tasks.
\end{itemize}

\section{Related Work}
\label{sec:related}

\paragraph{Vision-tactile manipulation.}
Touch is becoming a core input to manipulation models. At the sensing level, vision-based tactile sensors~\citep{yuan2017gelsight,lambeta2020digit} and their simulators~\citep{wang2022tacto,si2022taxim,akinola2025tacsl} provide high-resolution contact images at scale, from which general tactile representations are learned across sensors and modalities~\citep{higuera2025sparsh,zhao2025transferabletactiletransformers,feng2025anytouch,yang2024unitouch}. At the decision level, touch was first used to learn grasping and insertion~\citep{calandra2018more,lee2019makingsense}, then entered imitation learning policies and tactile foundation policies~\citep{huang20253dvitac,xue2025reactivediffusionpolicy,yuan2026ftp1generalistfoundationtactile}, and more recently world models, world--action models, and vision--language--action models~\citep{zhang2026contactworldmattersvisiontactileworld,lou2026dreamtacunifiedtactileworld,huang2026vitacworldscalingvisuotactileworld,neoteaiteam2026n0twamscalingtactilenativeworldaction,huang2025tactilevla,zhang2025vtla,ye2026learningfeelfuturedreamtacvla,neoteaiteam2026n0vtla}. Accordingly, VTDexManip, ManiFeel, UniVTAC, and SoftVTBench evaluate vision-tactile representations and policies in simulation~\citep{liu2025vtdexmanip,luu2025manifeel,chen2026univtacunifiedsimulationplatform,jing2026softvtbench}, while TacO and HT-Bench compare real tactile sensors and full-hand tactile representations~\citep{zorin2026taco,huang2026htbenchbenchmarkinglearningdexterous}. However, these models and benchmarks all assume that touch is reliable: models are typically trained on clean tactile data, benchmarks evaluate under ideal tactile conditions, and tactile noise appears only in side studies, such as Gaussian noise in VTDexManip and combined noise in Tactile Genesis~\citep{liu2025vtdexmanip,chung2026tactilegenesisexploringtactile}. As shown in Table~\ref{tab:comparison}, no benchmark systematically evaluates how models behave when touch fails.

\paragraph{Robustness benchmarks.}
\looseness=-1 Evaluating robustness under controlled perturbations is well established in other domains, along three lines. The first concerns perception models: ImageNet-C targets image recognition~\citep{hendrycks2019benchmarkingneuralnetworkrobustness}, and 3D detection corruption benchmarks, RoboBEV, and Robo3D target autonomous-driving perception and include sensor failures~\citep{dong2023benchmarking3dcorruptions,xie2023robobevrobustbirdseye,kong2023robo3d}. The second concerns multimodal systems: MultiBench and MuteBench examine missing modalities~\citep{liang2021multibenchmultiscalebenchmarksmultimodal,zheng2026mutebenchmodalityunavailabilitytolerance}. Other studies examine how missing modalities affect multimodal Transformers~\citep{ma2022multimodaltransformers} and how sensor misalignment affects LiDAR--camera fusion~\citep{yu2023benchmarkinglidarcamera}. The third concerns manipulation policies: The Colosseum perturbs color, texture, lighting, and camera pose~\citep{pumacay2024colosseum}, and LIBERO-Plus analyzes vision--language--action models under perturbed camera viewpoints, language instructions, and lighting~\citep{fei2025liberoplus}. These works leave our question open. The first two lines mostly target open-loop perception, where a corrupted input does not affect subsequent observations, whereas tactile manipulation is closed-loop and a fault-induced action changes the subsequent contact state. The third is closed-loop but perturbs vision, language, or the scene, not touch. \method brings this methodology to vision-tactile manipulation: it designs 14 faults grounded in the degradation modes documented in tactile sensor research~\citep{donlon2018gelslim,lambeta2020digit,davis2025polyurethane,wang2024largescale} (Section~\ref{sec:formulation}), measures their impact in closed loop, and reports both the mean and the worst-case degradation.

\clearpage
\begin{figure}[H]
  \centering
  \includegraphics[width=\textwidth]{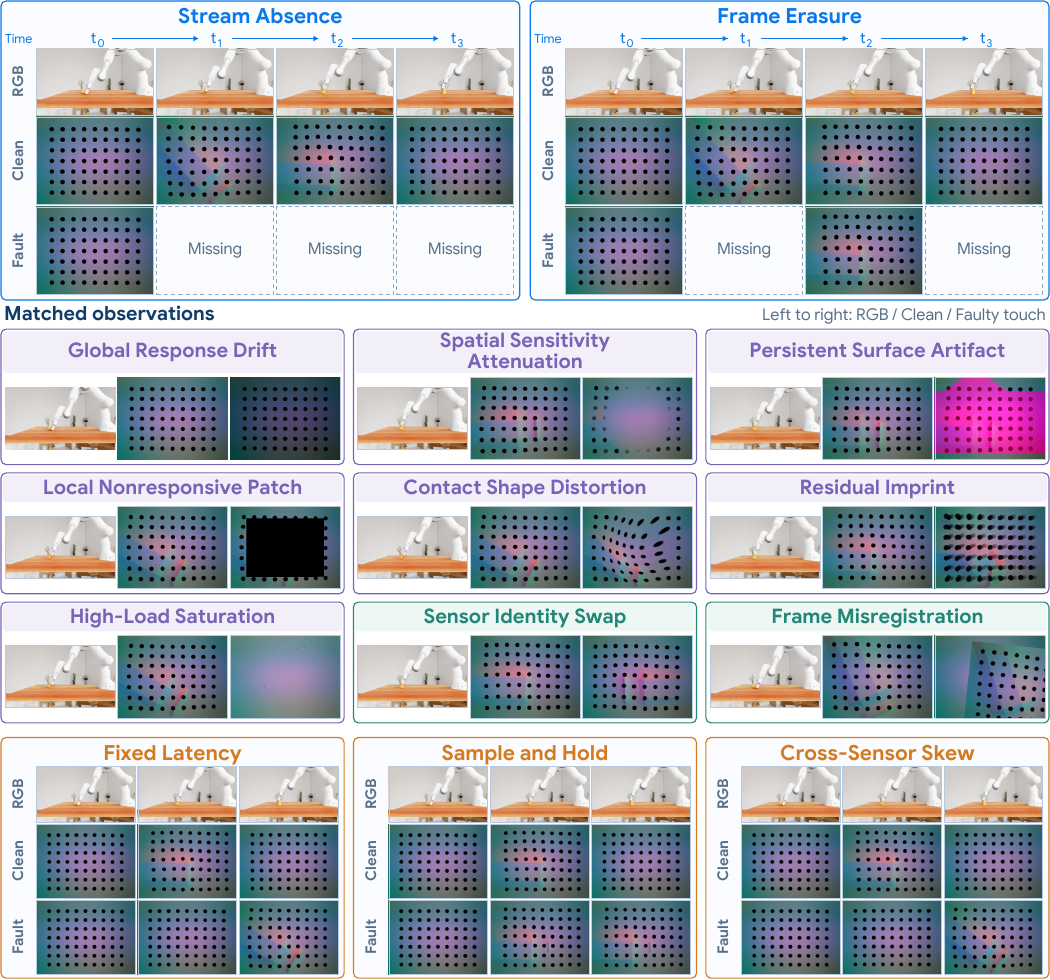}
  \caption{\textbf{Illustration of the 14 tactile faults.} Each panel shows the scene, the clean tactile image, and the result of replaying a fault offline on the same recorded Lift Can episode. \textcolor[HTML]{0878EA}{\textbf{Observation availability}} faults leave tactile frames missing (top); \textcolor[HTML]{7963B8}{\textbf{signal fidelity}} faults alter the image content, and \textcolor[HTML]{238778}{\textbf{contextual consistency}} faults deliver an image from the other finger or shifted from its calibrated position (middle); \textcolor[HTML]{D47B21}{\textbf{temporal integrity}} faults deliver images from earlier moments (bottom). The replay aligns contact events for comparison. Table~\ref{tab:supp_settings} gives the settings used in the separate closed-loop runs, and Appendix~\ref{supp:visualizations} explains the display adjustments.}
  \label{fig:recorded_fault_examples}
\end{figure}

\section{\texorpdfstring{The RoboTouch Benchmark}{The RoboTouch Benchmark}}
\label{sec:formulation}

The touch that vision-tactile manipulation models rely on is not always reliable in deployment, yet existing benchmarks evaluate them only under ideal touch. \method turns robustness to unreliable touch into a controlled and repeatable measurement (Figure~\ref{fig:operator_inventory}): it specifies how touch fails, applies these failures to any model during closed-loop execution, and measures the performance that is lost.

\subsection{\texorpdfstring{From Sensor Mechanisms to Tactile Faults}{From Sensor Mechanisms to Tactile Faults}}
\label{sec:taxonomy}

The fault design proceeds from sensor mechanisms to the observations a model receives. A vision-based tactile sensor, represented by the GelSight family, forms a tactile image through four parts: an elastomer with a reflective coating deforms under contact, internal illumination lights the deformed surface, a camera captures the image and a data link delivers it to the host, and calibration relates the image to sensor coordinates.

\clearpage
\begingroup
\setlength{\intextsep}{8pt}
\begin{table}[H]
  \centering
  \caption{\textbf{The 14 tactile faults in \method{}.} Each fault abstracts a failure or degradation mechanism of real sensors into a controlled effect on the tactile image, applied at one strong setting. $^\dagger$A failure of the camera and data link in deployment.}
  \label{tab:fault_taxonomy}
  \ReportTable{3}{1.1}
  \begin{tabularx}{\linewidth}{@{}l>{\raggedright\arraybackslash}p{.233\linewidth}>{\raggedright\arraybackslash}X>{\raggedright\arraybackslash}X@{}}
    \toprule
    \textbf{Dimension} & \textbf{Fault} & \textbf{Sensor mechanism} & \textbf{Effect on the tactile image} \\
    \midrule
    \textcolor[HTML]{0878EA}{\textbf{\begin{tabular}[t]{@{}l@{}}Observation\\availability\end{tabular}}}
      & A1: Stream Absence$^\dagger$ & Data link: transmission interruption~\citep{wang2024largescale} & All frames withheld for the whole episode \\
    \addlinespace[1.5pt]
      & A2: Frame Erasure$^\dagger$ & Data link: intermittent frame loss~\citep{xie2023robobevrobustbirdseye,yu2023benchmarkinglidarcamera} & About 85\% of frames withheld, in 0.13--0.6\,s bursts \\
    \midrule[.25pt]
    \textcolor[HTML]{7963B8}{\textbf{\begin{tabular}[t]{@{}l@{}}Signal\\fidelity\end{tabular}}}
      & F1: Global Response Drift & Illumination: dims with use~\citep{donlon2018gelslim} & RGB gains fall to 0.04, 0.12, and 0.30 \\
    \addlinespace[1.5pt]
      & F2: Spatial Sensitivity Attenuation & Elastomer: uneven wear~\citep{donlon2018gelslim} & Central contact response attenuated to near zero \\
    \addlinespace[1.5pt]
      & F3: Persistent Surface Artifact & Elastomer: tears and punctures~\citep{lambeta2020digit,davis2025polyurethane} & Fixed colored mark over most of the image \\
    \addlinespace[1.5pt]
      & F4: Local Nonresponsive Patch & Elastomer: dead regions~\citep{donlon2018gelslim} & 50--90\% of the image set to black, varying \\
    \addlinespace[1.5pt]
      & F5: Contact Shape Distortion & Contact interface: trapped particles~\citep{patel2021diggerfinger} & Local warping, during contact only \\
    \addlinespace[1.5pt]
      & F6: Residual Imprint & Elastomer: hysteresis~\citep{dang2026hydroshear} & Past responses persist, decaying over 1.2--2.4\,s \\
    \addlinespace[1.5pt]
      & F7: High-Load Saturation & Elastomer: saturation under high load~\citep{davis2025polyurethane} & Strong responses capped, during contact only \\
    \midrule[.25pt]
    \textcolor[HTML]{D47B21}{\textbf{\begin{tabular}[t]{@{}l@{}}Temporal\\integrity\end{tabular}}}
      & T1: Fixed Latency & Camera: limited frame rate~\citep{funk2024evetac} & Both fingers delayed by 1.6--2.8\,s \\
    \addlinespace[1.5pt]
      & T2: Sample and Hold$^\dagger$ & Data link: stalled stream~\citep{yu2023benchmarkinglidarcamera} & Repeated freezes on one frame for 1.2--2.4\,s \\
    \addlinespace[1.5pt]
      & T3: Cross-Sensor Skew & Data link: unsynchronized acquisition~\citep{wang2024largescale} & Right finger delayed by 1.6--2.8\,s \\
    \midrule[.25pt]
    \textcolor[HTML]{238778}{\textbf{\begin{tabular}[t]{@{}l@{}}Contextual\\consistency\end{tabular}}}
      & C1: Sensor Identity Swap$^\dagger$ & Data link: wrong channel assignment~\citep{lambeta2020digit} & Images of the two fingers exchanged \\
    \addlinespace[1.5pt]
      & C2: Frame Misregistration & Calibration: drift with hardware deformation~\citep{donlon2018gelslim} & Shift with intermittent slip and 4--8$^\circ$ rotation \\
    \bottomrule
  \end{tabularx}
\end{table}
\endgroup

\looseness=-1 Failures of such sensors are directly documented in three experiments. In GelSlim's durability test of more than 3,000 grasps, image brightness drops slowly, wear is uneven, signal strength weakens markedly after about 1,750 grasps, and regions where the coating has worn off no longer respond to contact~\citep{donlon2018gelslim}. In the abrasion test reported with DIGIT, two existing gels become unusable due to tears after five abrasion cycles~\citep{lambeta2020digit}. In a multi-sensor grasping experiment, adding a synchronization error to one sensor makes the grasp force exceed the intended level~\citep{wang2024largescale}. The remaining mechanisms, including trapped particles, hysteresis, saturation under high load, limited frame rate, and calibration drift, are listed with their sources in Table~\ref{tab:fault_taxonomy}.

Each failure is abstracted into a controlled fault applied to the model's tactile input, $\widetilde{X}_t=F(X_{0:t})$, where $F$ uses only observations that have already occurred. Each fault changes one property of the observation and leaves the rest untouched, so a change in performance can be traced to that property. Each fault takes one strong setting, chosen to probe the model's sensitivity to that kind of failure. Table~\ref{tab:fault_taxonomy} lists, for each fault, the component and mechanism it comes from, its realization on the tactile image, and its setting.

A model sees only the observation, so the faults are grouped by the observation property they violate. An observation has four properties: whether it arrives, what it contains, which moment it belongs to, and which sensor and location it comes from. The 14 faults accordingly fall into four dimensions (Figure~\ref{fig:recorded_fault_examples}): observation availability (A1--A2), signal fidelity (F1--F7), temporal integrity (T1--T3), and \mbox{contextual consistency (C1--C2)}.

Two traits motivate closed-loop evaluation. First, stale images and images from the other finger can look plausible in isolation, just as a failed sensor can return valid-looking values~\citep{lee2020detectrejectcorrect}. Second, the effects depend on contact and action. Latency varies as a queue builds up and drains, freezes alternate with recovery, and shape distortion and saturation appear only during contact.

\begin{figure}[H]
  \centering
  \includegraphics[width=\linewidth]{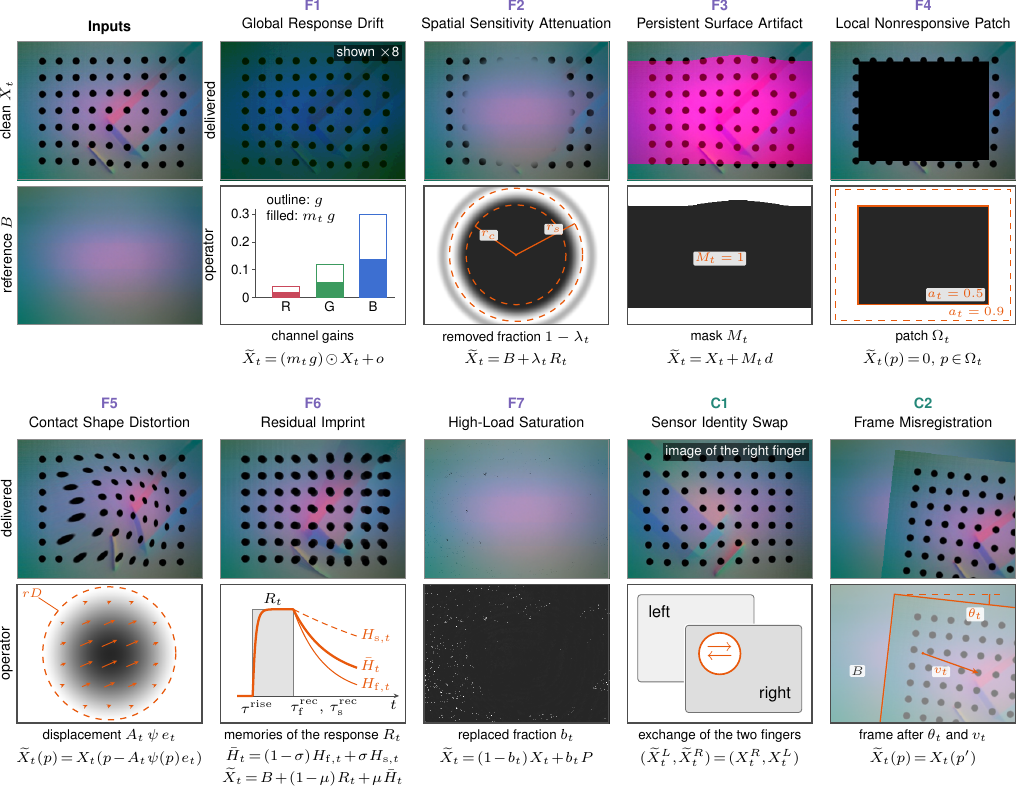}
  \caption{\textbf{How nine faults change the tactile image or its spatial interpretation.}
  The inputs are the clean left-finger image $X_t$ from Lift Can at $1.33$\,s and a marker-free reference $B$ with no contact. Each panel pairs the image delivered to the policy (above) with the operation that produced it (below). Gray maps run from 0 (white) to 1 (black). Orange marks the quantities used in each operation. The F6 and C1 diagrams are schematic. We increase the brightness of the F1 example by $8\times$ for display only.}
  \label{fig:image_operators}
\end{figure}

\begin{figure}[H]
  \centering
  \includegraphics[width=\linewidth]{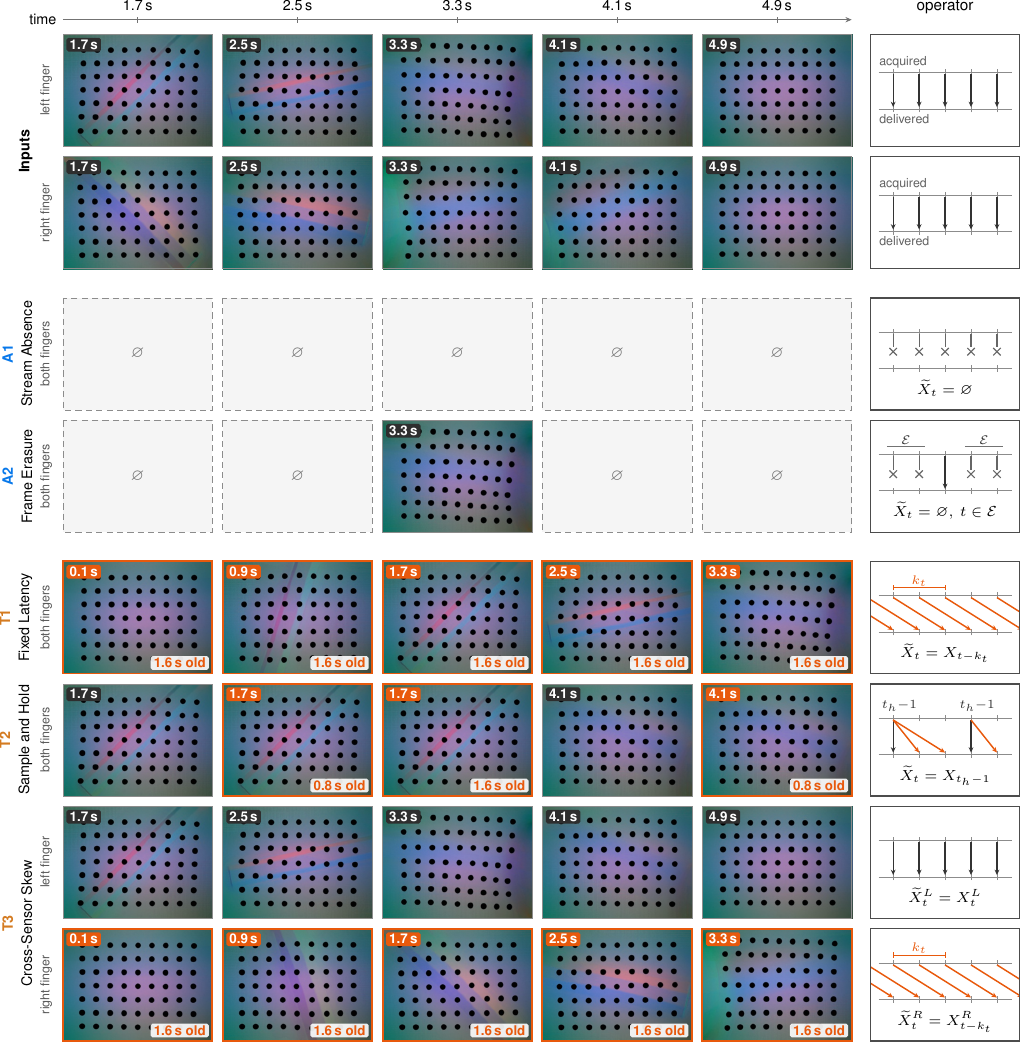}
  \caption{\textbf{Which frame reaches the policy?} The first two rows show the left and right inputs from Lift Bottle. Each column marks a delivery time. Black tags identify current frames, orange tags give the acquisition time and age of earlier frames, and $\varnothing$ marks missing input. At right, arrows link acquisition to delivery and crosses mark dropped frames. The five columns illustrate the operators. Table~\ref{tab:supp_settings} specifies the schedules used in evaluation.}
  \label{fig:frame_delivery}
\end{figure}

Across these four dimensions, nine faults transform tactile images or exchange them between fingers (Figure~\ref{fig:image_operators}), and five determine which frames reach the policy and when (Figure~\ref{fig:frame_delivery}). Appendix~\ref{supp:faults} gives the full operators and their parameters.

\clearpage

\subsection{Transforming the Tactile Image}
\label{sec:image_operators}

Let $X_t$ be a clean image, $B$ the no-contact reference without markers, and $R_t=X_t-B$ the response, which includes the markers.

\paragraph{Changes in sensitivity and surface appearance.}
F1 changes channel gains across the whole image. F2 attenuates the response locally. Where its spatial weight $\lambda_t$ reaches zero, the delivered image $\widetilde X_t=B+\lambda_t R_t$ returns to the reference. F3 adds a color offset inside a damaged region. F4 sets every pixel in a varying rectangular patch to zero.

Two faults can hide the same contact and still leave the policy with different evidence. In Figure~\ref{fig:image_operators}, the center of the F2 image resembles an untouched sensor, while the center of the F4 image is black.

\paragraph{Contact shape and history.}
F5 warps the contact pattern while the finger touches the object. In F6, an imprint can persist after release. Its two memory traces rise quickly with the contact response and decay with time constants of 1.2 and 2.4\,s. A single F6 image can therefore contain traces of earlier contacts. F7 saturates much of the image, so the policy can still see that contact occurred but may lose its location and shape.

\paragraph{Sensor identity and coordinates.}
C1 exchanges the left and right images. Each remains a valid observation of the opposite finger. C2 keeps the finger identity but translates and rotates the image relative to the sensor's calibrated coordinates.

\clearpage

\subsection{Selecting Frames for Delivery}
\label{sec:frame_delivery}

\paragraph{Loss of a frame or a stream.}
Once the fault begins, A1 withholds all subsequent frames. A2 drops frames in bursts, marking the erased time steps in $\mathcal E$. The policy receives an all-zero image at each missing observation. In Figure~\ref{fig:frame_delivery}, A2 delivers the frame at 3.3\,s while A1 remains silent.

\paragraph{A delay and a hold can look identical.}
At 3.3\,s in the example, both T1 and T2 deliver the image acquired at 1.7\,s. At 4.1\,s they diverge. T1 advances to the 2.5\,s image, still 1.6\,s behind. T2 releases the hold and delivers the current 4.1\,s image. In general, T1 reads a frame $k_t$ observations back, while T2 repeats the last frame acquired before the hold began at $t_h$.

\paragraph{Agreement between fingers.}
T1 delays both fingers together. T3 delays only the right finger. At 3.3\,s the policy therefore receives a current left image alongside a right image from 1.7\,s. Each image is plausible on its own, yet the pair can describe two different stages of a grasp.

\clearpage
\begin{table}[H]
\centering
\captionsetup{justification=raggedright}
\caption{\textbf{Model inputs and execution rates.} The two rates describe action execution and tactile sampling. The chunk column counts actions executed per prediction. FTP-1 uses the wrist camera only on \mbox{Insert Tube and Lift Can ($\dagger$).}}
\label{tab:supp_models}
\ReportTable{3.5}{1.13}
\begin{tabular*}{\linewidth}{@{\extracolsep{\fill}}lllcrrc@{}}
\toprule
\textbf{Model} & \textbf{Cameras} & \textbf{State and action} & \textbf{Chunk} & \textbf{Action} & \textbf{Tactile} & \textbf{Tasks}\\
\midrule
ACT & Head & Joint positions & 1 & 120\,Hz & 120\,Hz & 8\\
FTP-1 & Head, wrist$^\dagger$ & Joint positions & 1 & 120\,Hz & 120\,Hz & 6\\
$N_0$-TWAM & Head, wrist & End-effector pose & 24 & 60\,Hz & 60\,Hz & 8\\
$N_0$-VTLA & Head, wrist & Joint positions & 50 & 10\,Hz & 60\,Hz & 7\\
\bottomrule
\end{tabular*}
\end{table}

\subsection{Closed-Loop Fault Injection}
\label{sec:construction}

Perception robustness benchmarks corrupt a fixed validation set~\citep{hendrycks2019benchmarkingneuralnetworkrobustness,dong2023benchmarking3dcorruptions,kong2023robo3d,xie2023robobevrobustbirdseye}. A manipulation model produces its own observations as it acts, so \method applies faults during closed-loop execution. It uses the eight manipulation tasks of UniVTAC~\citep{chen2026univtacunifiedsimulationplatform}, in which a robot with GelSight Mini fingertip sensors performs insertion, lifting, extraction, placement, and tactile discrimination in simulation. Each task is evaluated under the 14 faults, with the fault-free Clean condition as the reference.

The simulator renders a clean tactile image at each observation (Figure~\ref{fig:operator_inventory}, top). At test time, an operator transforms this image before the model's adapter processes it. The model receives one frame per observation, with an all-zero image for missing input and no flag identifying the fault. The operator resets at the start of each episode and leaves the first observation clean. From the second observation onward, it acts on both fingers unless specified otherwise. The operator changes only the tactile image. We leave the policy weights, vision, proprioception, and simulator physics unchanged. The policy acts on the delivered observations, and the simulator advances to the next step.

\paragraph{Matching faults across policies.}
For each task and fault, the policies share a fault seed and a schedule in physical time. A 1.6\,s delay spans 192 tactile frames at 120\,Hz and 96 at 60\,Hz. For $N_0$-VTLA, this conversion uses its 60\,Hz tactile stream even though the policy acts at 10\,Hz. Replaying a schedule on the same clean stream reproduces the delivered frames exactly. In closed loop, contact can differ across policies. For example, F5 and F7 act only during contact, which begins at 0.8\,mm of gel indentation and ends below 0.3\,mm. We record the frames each policy receives (Appendices~\ref{supp:faults}, \ref{supp:injection}, and~\ref{supp:reproducibility}).

\subsection{\texorpdfstring{Evaluation Metrics}{Evaluation Metrics}}
\label{sec:metrics}

Clean success shows how well a model performs under ideal touch. The metrics below show how much it loses when touch becomes unreliable, which fault hurts it most, and on which task it fails.

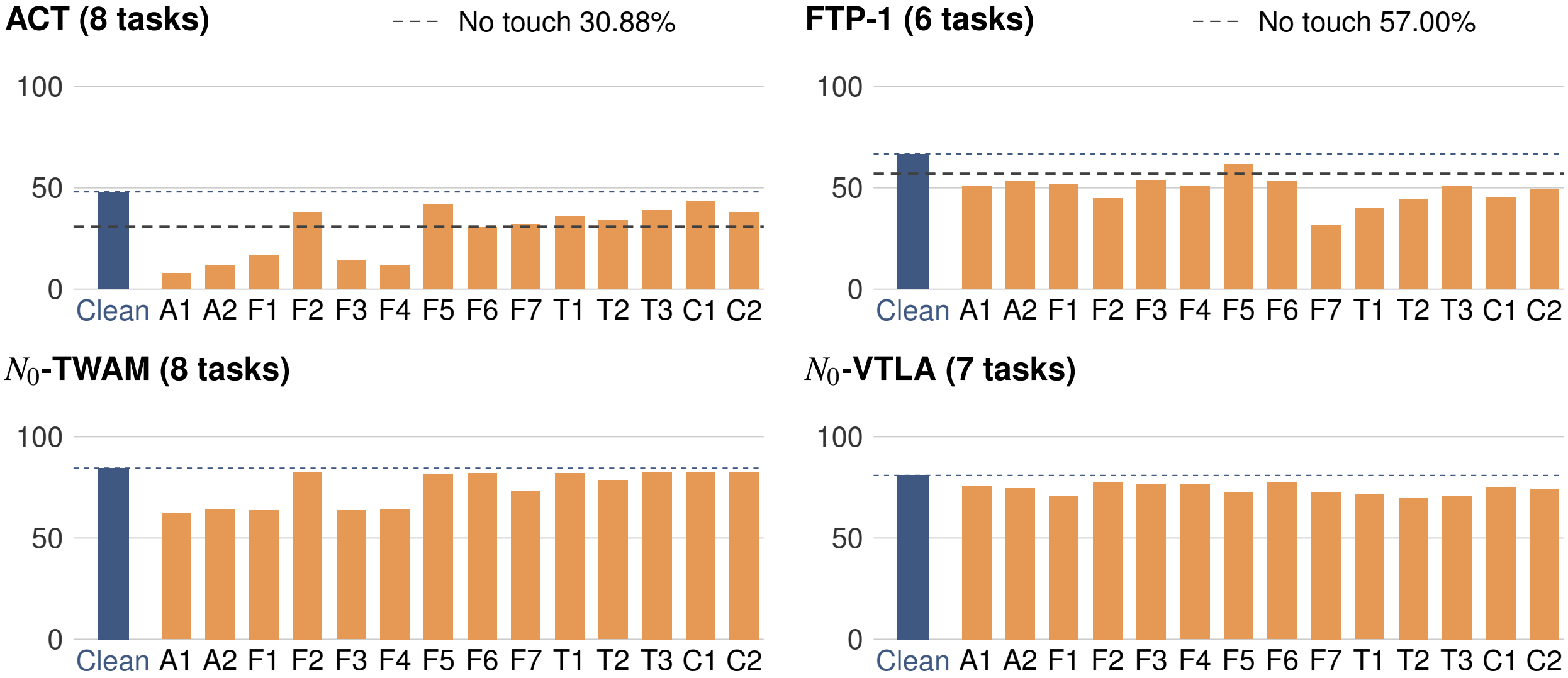
\begin{figure}[H]
  \centering
  \resizebox{\linewidth}{!}{%
  \begin{tikzpicture}[x=1pt,y=1pt,every node/.style={inner sep=0pt,outer sep=0pt,font=\sffamily\fontsize{8.8}{10}\selectfont}]
    \definecolor{cleanbar}{HTML}{3E5882}
    \definecolor{faultbar}{HTML}{E69954}
    \newcommand{\successpanel}[6]{%
      \begin{scope}[shift={(#1,#2)}]
        \node[anchor=west,font=\sffamily\small\bfseries] at (0,78) {#3};
        \ifnum#4>0
          \draw[black!75,densely dashed] (113,78)--(128,78);
          \node[anchor=west] at (132,78) {No touch #5\%};
        \fi
        \foreach \v in {0,50,100}{
          \draw[black!20,line width=.35pt] (20,\v*.59)--(221,\v*.59);
          \node[anchor=east,text=black!80] at (17,\v*.59) {\v};
        }
        \foreach \v [count=\i from 0] in {#6}{
          \ifnum\i=0
            \fill[cleanbar] (27,0) rectangle (36,\v*.59);
            \draw[cleanbar,dash pattern=on 1.5pt off 1.5pt] (20,\v*.59)--(221,\v*.59);
          \else
            \fill[faultbar] (33+\i*12.72,0) rectangle (41.5+\i*12.72,\v*.59);
          \fi
        }
        \ifnum#4>0
          \draw[black!75,densely dashed,line width=.7pt] (20,#5*.59)--(221,#5*.59);
        \fi
        \node[anchor=north,text=cleanbar] at (31.5,-3) {Clean};
        \foreach \key [count=\i] in {A1,A2,F1,F2,F3,F4,F5,F6,F7,T1,T2,T3,C1,C2}{
          \node[anchor=north] at (37.25+\i*12.72,-3) {\key};
        }
      \end{scope}}
    \successpanel{0}{102}{ACT (8 tasks)}{1}{30.88}{48.0,7.8,12.1,16.5,37.9,14.4,11.5,42.1,30.5,32.1,35.8,34.1,39.1,43.3,38.0}
    \successpanel{233}{102}{FTP-1 (6 tasks)}{1}{57.00}{66.7,51.2,53.3,51.7,44.8,54.0,50.7,61.5,53.3,31.8,39.8,44.2,50.7,45.3,49.3}
    \successpanel{0}{0}{$N_0$-TWAM (8 tasks)}{0}{0}{84.5,62.4,64.0,63.9,82.4,63.6,64.3,81.6,82.1,73.3,82.0,78.5,82.5,82.3,82.4}
    \successpanel{233}{0}{$N_0$-VTLA (7 tasks)}{0}{0}{80.9,76.0,74.7,70.6,77.7,76.6,76.7,72.3,77.6,72.4,71.4,69.6,70.7,75.0,74.3}
  \end{tikzpicture}}\par
  \caption{\textbf{Models with faulty touch can fall below their no-tactile baselines.}
Blue and orange bars show Clean and faulty success rates (\%). Dashed lines mark Clean (blue) and published controls (black) for vision-only ACT~\citep{chen2026univtacunifiedsimulationplatform} and $\pi_{0.5}$ with matched pretraining~\citep[Appendix~F.1]{yuan2026ftp1generalistfoundationtactile}. ACT falls below its control under 6 of 14 faults and FTP-1 under 13.}
  \label{fig:no_tactile_comparison}
\end{figure}

For an evaluated model, let $\mathcal{U}$ be its set of tasks and $\mathcal{F}$ the set of 14 faults. $S_{u,f}$ denotes its success rate (\%) on task $u\in\mathcal{U}$ under fault $f\in\mathcal{F}$, and $S^{\mathrm{clean}}_{u}$ its Clean success rate on task $u$. We write $\overline{S}_f=\tfrac{1}{|\mathcal{U}|}\sum_{u}S_{u,f}$, $\overline{S}_u=\tfrac{1}{|\mathcal{F}|}\sum_{f}S_{u,f}$, and $\overline{S}^{\mathrm{clean}}=\tfrac{1}{|\mathcal{U}|}\sum_{u}S^{\mathrm{clean}}_u$. Clean success rates differ widely across models and tasks, so we measure degradation by the relative drop, the fraction of Clean success that is lost, under a single fault and on a single task:
\begin{equation}
\mathrm{RD}_{\mathcal{F}}(f)=\frac{\overline{S}^{\mathrm{clean}}-\overline{S}_f}{\overline{S}^{\mathrm{clean}}},\ \ 
\mathrm{RD}_{\mathcal{U}}(u)=\frac{S^{\mathrm{clean}}_u-\overline{S}_u}{S^{\mathrm{clean}}_u}.
\label{eq:degradation}
\end{equation}
For a group of faults, such as one dimension, we average $\mathrm{RD}_{\mathcal{F}}(f)$ over the group; for one task under one fault, we use $(S^{\mathrm{clean}}_u-S_{u,f})/S^{\mathrm{clean}}_u$. Robustness benchmarks usually report the mean loss over corruptions~\citep{hendrycks2019benchmarkingneuralnetworkrobustness,dong2023benchmarking3dcorruptions,kong2023robo3d,xie2023robobevrobustbirdseye}. Because a mean can hide a severe drop under one fault or on one task, we report the mean together with the worst case along each axis:
\begin{equation}
\begin{aligned}
\mathrm{mRD}&=\frac{1}{|\mathcal{F}|}\sum_{f\in\mathcal{F}}\mathrm{RD}_{\mathcal{F}}(f),\\
\mathrm{wRD}_{\mathcal{F}}&=\max_{f\in\mathcal{F}}\mathrm{RD}_{\mathcal{F}}(f),\quad
\mathrm{wRD}_{\mathcal{U}}=\max_{u\in\mathcal{U}}\mathrm{RD}_{\mathcal{U}}(u).
\end{aligned}
\label{eq:metrics}
\end{equation}
$\mathrm{mRD}$ is the mean relative drop, and $\mathrm{wRD}_{\mathcal{F}}$ and $\mathrm{wRD}_{\mathcal{U}}$ are the worst-fault and worst-task drops; all drops are reported in percent. For models with a published no-tactile baseline, we also compare their mean success under faults with that baseline (Figure~\ref{fig:no_tactile_comparison}).

\clearpage
\begin{table}[H]
\centering
\caption{\textbf{Overall success and relative drops (\%).} Clean and Faults give mean success on each model's supported tasks. We also compute mRD on the five shared tasks. The last two columns identify the largest relative drops on the full supported set (Eq.~\ref{eq:metrics}).}
\label{tab:main_results}
\ReportTable{3.5}{1.13}
\begin{tabular*}{\linewidth}{@{\extracolsep{\fill}}lrrr rll@{}}
\toprule
& \multicolumn{2}{c}{\textbf{Success} $\uparrow$} & \multicolumn{2}{c}{\textbf{mRD} $\downarrow$} & \multicolumn{2}{c}{\textbf{Worst relative drop} $\downarrow$} \\
\cmidrule(lr){2-3}\cmidrule(lr){4-5}\cmidrule(l){6-7}
\textbf{Model} & Clean & Faults & All & Shared & Fault ($\mathrm{wRD}_{\mathcal{F}}$) & Task ($\mathrm{wRD}_{\mathcal{U}}$)\\
\midrule
ACT & 48.0 & 28.2 & 41.2 & 37.1 & 83.9 (A1) & 68.2 (Insert Hole) \\
FTP-1 & 66.7 & 48.7 & 27.0 & 29.6 & 52.3 (F7) & 86.7 (Insert Hole) \\
$N_0$-TWAM & 84.5 & 74.7 & 11.7 & 11.0 & 26.2 (A1) & 43.4 (Lift Can) \\
$N_0$-VTLA & 80.9 & 74.0 & 8.5 & 9.9 & 14.0 (T2) & 19.2 (Lift Can) \\
\bottomrule
\end{tabular*}
\end{table}

\section{Experiments}
\label{sec:results}

\subsection{Experimental Setup}
\label{sec:benchmark}

We evaluate four vision-tactile models with their officially released weights (Appendix~\ref{supp:models}). ACT and $N_0$-TWAM cover all eight tasks, FTP-1 covers six, and $N_0$-VTLA covers seven. This gives 29 model--task pairs, 406 fault conditions, and 29 Clean baselines. Following the UniVTAC evaluation protocol~\citep{chen2026univtacunifiedsimulationplatform}, we measure each success rate over 100 episodes. All models evaluated on a task share the same 100 initial states across all 15 conditions (Appendix~\ref{supp:protocol}).

\subsection{Main Results}
\label{sec:main_results}
\label{sec:analysis}

Tactile faults lower the average success rate of every model (Table~\ref{tab:main_results}). ACT falls from 48.0\% to 28.2\%, FTP-1 from 66.7\% to 48.7\%, $N_0$-TWAM from 84.5\% to 74.7\%, and $N_0$-VTLA from 80.9\% to 74.0\%. The mean relative drop ($\mathrm{mRD}$) ranges from 8.5\% to 41.2\%.

The worst case is far more severe than the mean. The worst-fault drop $\mathrm{wRD}_{\mathcal{F}}$ is 14.0--83.9\%, 1.6--2.2 times $\mathrm{mRD}$, and the worst-task drop $\mathrm{wRD}_{\mathcal{U}}$ is 19.2--86.7\%, 1.7--3.7 times $\mathrm{mRD}$.

\paragraph{Shared tasks.}
\label{sec:shared}
Restricting mRD to Insert Hole, Insert Tube, Lift Can, Pull Out Key, and Put Bottle in Shelf changes each estimate by at most 4.1 percentage points and preserves the ranking.

Beyond these overall numbers, the results reveal three key observations.

\paragraph{Unreliable touch may no longer be beneficial.}
Under ideal conditions, touch raises the mean success rate of ACT from 30.9\% for its vision-only version to 48.0\%. Under faults, ACT averages only 28.2\%, below its vision-only version, and FTP-1 averages 48.7\%, below its no-tactile baseline of 57.0\% (Figure~\ref{fig:no_tactile_comparison}).

The distinction between training without touch and losing it at test time matters. When the tactile stream is absent, ACT succeeds in only 7.8\% of episodes and falls below vision-only ACT on seven of the eight tasks (Tables~\ref{tab:univtac_success} and~\ref{tab:task_fault_detail}).

\clearpage
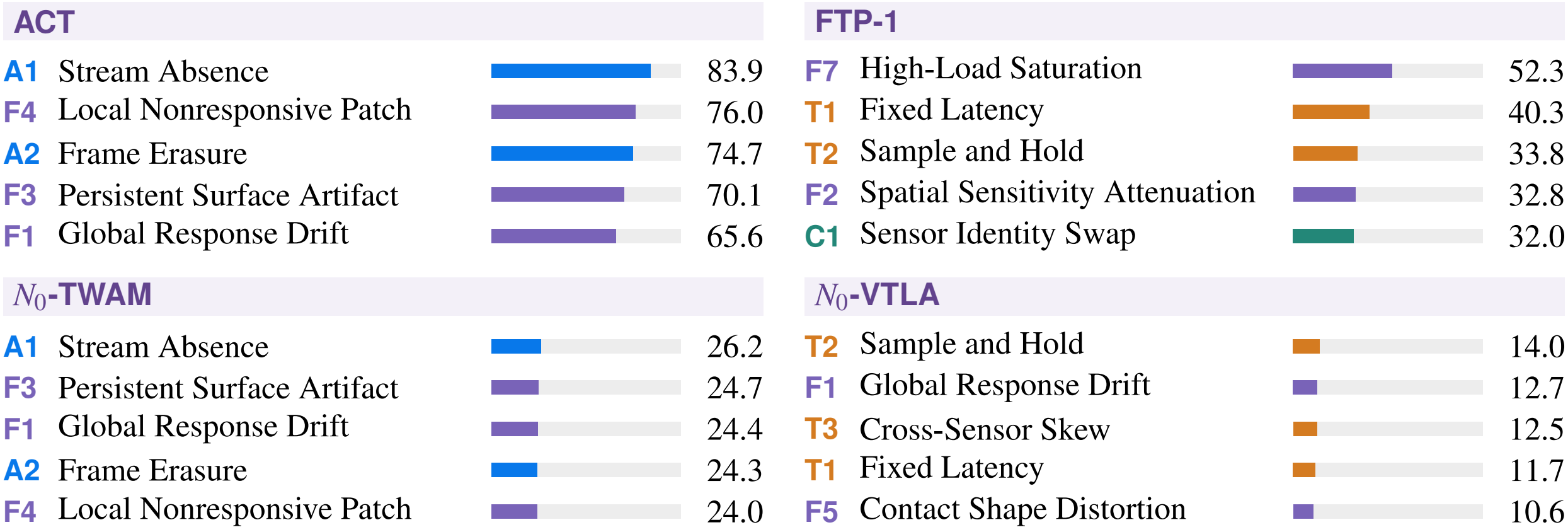
\begin{figure}[H]
  \centering
  \resizebox{\linewidth}{!}{%
  \begin{tikzpicture}[x=1pt,y=1pt,every node/.style={inner sep=0pt,outer sep=0pt,font=\fontsize{9.4}{11}\selectfont}]
    \newcommand{\rankpanel}[3]{%
      \fill[reportbackground] (#1,#2-5) rectangle (#1+221,#2+6);
      \node[anchor=west,font=\sffamily\bfseries\fontsize{9.5}{11}\selectfont,text=reportblue] at (#1+3,#2+.3) {#3};}
    \newcommand{\rankitem}[5]{%
      \node[anchor=west,text=rtdim#2,font=\sffamily\bfseries\fontsize{9}{10}\selectfont] at (0,#1) {#2#3};
      \node[anchor=west] at (16,#1) {#4};
      \fill[black!7] (142,#1-2.1) rectangle (197,#1+2.1);
      \fill[rtdim#2] (142,#1-2.1) rectangle (142+#5*.55,#1+2.1);
      \node[anchor=east] at (221,#1) {#5};}
    \rankpanel{0}{0}{ACT}
    \rankitem{-14}{A}{1}{Stream Absence}{83.9}
    \rankitem{-26}{F}{4}{Local Nonresponsive Patch}{76.0}
    \rankitem{-38}{A}{2}{Frame Erasure}{74.7}
    \rankitem{-50}{F}{3}{Persistent Surface Artifact}{70.1}
    \rankitem{-62}{F}{1}{Global Response Drift}{65.6}
    \begin{scope}[shift={(233,0)}]
      \rankpanel{0}{0}{FTP-1}
      \rankitem{-14}{F}{7}{High-Load Saturation}{52.3}
      \rankitem{-26}{T}{1}{Fixed Latency}{40.3}
      \rankitem{-38}{T}{2}{Sample and Hold}{33.8}
      \rankitem{-50}{F}{2}{Spatial Sensitivity Attenuation}{32.8}
      \rankitem{-62}{C}{1}{Sensor Identity Swap}{32.0}
    \end{scope}
    \begin{scope}[shift={(0,-80)}]
      \rankpanel{0}{0}{$N_0$-TWAM}
      \rankitem{-14}{A}{1}{Stream Absence}{26.2}
      \rankitem{-26}{F}{3}{Persistent Surface Artifact}{24.7}
      \rankitem{-38}{F}{1}{Global Response Drift}{24.4}
      \rankitem{-50}{A}{2}{Frame Erasure}{24.3}
      \rankitem{-62}{F}{4}{Local Nonresponsive Patch}{24.0}
    \end{scope}
    \begin{scope}[shift={(233,-80)}]
      \rankpanel{0}{0}{$N_0$-VTLA}
      \rankitem{-14}{T}{2}{Sample and Hold}{14.0}
      \rankitem{-26}{F}{1}{Global Response Drift}{12.7}
      \rankitem{-38}{T}{3}{Cross-Sensor Skew}{12.5}
      \rankitem{-50}{T}{1}{Fixed Latency}{11.7}
      \rankitem{-62}{F}{5}{Contact Shape Distortion}{10.6}
    \end{scope}
  \end{tikzpicture}}\par\vspace{3pt}
  \caption{\textbf{The five most harmful faults for each model.} Bars show relative drops from Clean (\%). Colors identify the four fault dimensions in Table~\ref{tab:fault_taxonomy}.}
  \label{fig:supp_top5}
\end{figure}

\begin{table}[H]
\centering
\caption{\textbf{Success and relative drop by task (\%).} Faults averages success over 14 faults. Bold task drops mark each model's worst task. Avg. gives overall rates and mRD. Dashes denote missing results. The Clean-only Lift Bottle result for $N_0$-VTLA is excluded from its average. The vision-only ACT results come from UniVTAC~\citep{chen2026univtacunifiedsimulationplatform}.}
\label{tab:univtac_success}
\ReportTable{2.6}{1.09}
\begin{tabularx}{\linewidth}{@{}l@{\hspace{6pt}}l*{7}{>{\centering\arraybackslash}X}cc}
\toprule
\textbf{Model} & \textbf{Condition} & {\bfseries\shortstack{Insert\\HDMI}} & {\bfseries\shortstack{Insert\\Hole}} & {\bfseries\shortstack{Insert\\Tube}} & {\bfseries\shortstack{Grasp\\Classify}} & {\bfseries\shortstack{Lift\\Can}} & {\bfseries\shortstack{Lift\\Bottle}} & {\bfseries\shortstack{Pull Out\\Key}} & {\bfseries\shortstack{Put Bottle\\in Shelf}} & \textbf{Avg.} \\
\midrule
\multirow{4}{*}{\textbf{ACT}} & Vision-only & 15 & 19 & 45 & 50 & 20 & 42 & 28 & 28 & \textbf{30.9} \\
 & Clean & 28 & 24 & 56 & 99 & 29 & 71 & 46 & 31 & \textbf{48.0} \\
 & \cellcolor{reportbackground}Faults & \cellcolor{reportbackground}18 & \cellcolor{reportbackground}8 & \cellcolor{reportbackground}40 & \cellcolor{reportbackground}62 & \cellcolor{reportbackground}13 & \cellcolor{reportbackground}29 & \cellcolor{reportbackground}36 & \cellcolor{reportbackground}20 & \cellcolor{reportbackground}\textbf{28.2} \\
 & $\mathrm{RD}_{\mathcal{U}}$ (\%) $\downarrow$ & 36 & \textbf{68} & 29 & 37 & 55 & 60 & 21 & 35 & \textbf{41.2} \\
\midrule
\multirow{3}{*}{\textbf{FTP-1}} & Clean & -- & 64 & 79 & -- & 65 & 97 & 48 & 47 & \textbf{66.7} \\
 & \cellcolor{reportbackground}Faults & \cellcolor{reportbackground}-- & \cellcolor{reportbackground}9 & \cellcolor{reportbackground}77 & \cellcolor{reportbackground}-- & \cellcolor{reportbackground}59 & \cellcolor{reportbackground}79 & \cellcolor{reportbackground}34 & \cellcolor{reportbackground}34 & \cellcolor{reportbackground}\textbf{48.7} \\
 & $\mathrm{RD}_{\mathcal{U}}$ (\%) $\downarrow$ & -- & \textbf{87} & 2 & -- & 9 & 19 & 29 & 28 & \textbf{27.0} \\
\midrule
\multirow{3}{*}{\textbf{$N_0$-TWAM}} & Clean & 68 & 99 & 98 & 94 & 93 & 58 & 79 & 87 & \textbf{84.5} \\
 & \cellcolor{reportbackground}Faults & \cellcolor{reportbackground}65 & \cellcolor{reportbackground}96 & \cellcolor{reportbackground}96 & \cellcolor{reportbackground}92 & \cellcolor{reportbackground}53 & \cellcolor{reportbackground}34 & \cellcolor{reportbackground}77 & \cellcolor{reportbackground}84 & \cellcolor{reportbackground}\textbf{74.7} \\
 & $\mathrm{RD}_{\mathcal{U}}$ (\%) $\downarrow$ & 4 & 3 & 2 & 2 & \textbf{43} & 41 & 2 & 3 & \textbf{11.7} \\
\midrule
\multirow{3}{*}{\textbf{$N_0$-VTLA}} & Clean & 25 & 95 & 99 & 100 & 88 & 99 & 99 & 60 & \textbf{80.9} \\
 & \cellcolor{reportbackground}Faults & \cellcolor{reportbackground}23 & \cellcolor{reportbackground}92 & \cellcolor{reportbackground}92 & \cellcolor{reportbackground}98 & \cellcolor{reportbackground}71 & \cellcolor{reportbackground}-- & \cellcolor{reportbackground}86 & \cellcolor{reportbackground}57 & \cellcolor{reportbackground}\textbf{74.0} \\
 & $\mathrm{RD}_{\mathcal{U}}$ (\%) $\downarrow$ & 9 & 3 & 8 & 2 & \textbf{19} & -- & 13 & 6 & \textbf{8.5} \\
\bottomrule
\end{tabularx}
\end{table}

\paragraph{Sensitivity to fault types differs across models.}
\label{sec:sensitivity}
Intuitively, losing touch entirely should be the worst case. This holds for ACT and $N_0$-TWAM. Stream Absence (A1) lowers their success rates from 48.0\% to 7.8\% and from 84.5\% to 62.4\%, respectively (Figure~\ref{fig:supp_top5}). The five most harmful faults for both models remove most or all of the contact signal (Appendix~\ref{supp:contact}).

Without the tactile stream, FTP-1 still reaches 51.2\%, yet High-Load Saturation and Fixed Latency bring it down to 31.8\% and 39.8\%. $N_0$-VTLA reaches 76.0\% without the tactile stream and falls to 69.6\% under Sample and Hold. FTP-1 and $N_0$-TWAM have similar drops under availability faults (21.6\% and 25.2\%) but differ eightfold under temporal faults (32.7\% and 4.1\%, Table~\ref{tab:fault_success}).

\paragraph{Degradation concentrates in specific tasks.}
\label{sec:task}
The $\mathrm{mRD}$ alone hides how degradation is distributed over tasks. $N_0$-TWAM has an $\mathrm{mRD}$ of only 11.7\%, yet its success rate falls from 93\% to 53\% on Lift Can and from 58\% to 34\% on Lift Bottle. The relative drop stays below 5\% on each of the other six tasks. FTP-1 and ACT lose the most on Insert Hole, where they fall from 64\% to 9\% and from 24\% to 8\%, respectively (Table~\ref{tab:univtac_success}).

In 194 of the 406 conditions, the relative drop is at most 5\%. Yet 16 of the 29 model--task pairs lose at least 30\% of their Clean success under at least one fault. In 33 conditions, all 100 episodes fail. Insert Hole (11), Lift Bottle (10), and Lift Can (8) account for 29 of these cases (Table~\ref{tab:task_fault_detail}).

How fragile a task is under faults also depends on the model. Without the tactile stream, ACT and $N_0$-TWAM fail every episode on Lift Can, while FTP-1 falls from 65\% to 62\% and $N_0$-VTLA from 88\% to 87\%. For ACT and $N_0$-TWAM, success has already reached zero under A1, so no other fault can lower it further. For FTP-1 and $N_0$-VTLA, a corrupted signal can be more harmful than losing touch altogether.

\clearpage
\begin{table}[H]
  \centering
  \caption{\textbf{When corrupted touch is worse than missing touch.} For each pair shown, at least one fault lowers success by more than ten percentage points below A1. Lowest gives the minimum success rate (\%) among the other 13 faults. Count gives the number crossing that threshold.}
  \label{tab:supp_worse}
  \ReportTable{3.5}{1.075}
  \begin{tabular*}{\linewidth}{@{\extracolsep{\fill}}llccccc@{}}
    \toprule
    \textbf{Model} & \textbf{Task} & Clean & \textcolor{rtdimA}{\textbf{A1}} & Lowest & Fault & Count \\
    \midrule
    ACT & Insert HDMI & 28 & 22 & 0 & \textcolor{rtdimF}{\textbf{F3}} & 3 \\
    FTP-1 & Lift Can & 65 & 62 & 48 & \textcolor{rtdimT}{\textbf{T3}} & 2 \\
    FTP-1 & Lift Bottle & 97 & 90 & 24 & \textcolor{rtdimF}{\textbf{F7}} & 5 \\
    FTP-1 & Pull Out Key & 48 & 36 & 3 & \textcolor{rtdimF}{\textbf{F7}} & 2 \\
    FTP-1 & Put Bottle in Shelf & 47 & 42 & 15 & \textcolor{rtdimT}{\textbf{T1}} & 5 \\
    $N_0$-VTLA & Insert Hole & 95 & 94 & 82 & \textcolor{rtdimT}{\textbf{T3}} & 1 \\
    $N_0$-VTLA & Lift Can & 88 & 87 & 45 & \textcolor{rtdimT}{\textbf{T3}} & 8 \\
    $N_0$-VTLA & Pull Out Key & 99 & 80 & 59 & \textcolor{rtdimF}{\textbf{F1}} & 2 \\
    \bottomrule
  \end{tabular*}
\end{table}

\phantomsection\label{sec:corrupted}
On Lift Can, $N_0$-VTLA reaches 87\% without touch but only 45--57\% under the three temporal faults. FTP-1 on Lift Bottle succeeds in 90\% of episodes without touch and only 24\% with saturated touch. For eight of the 29 model--task pairs, at least one fault lowers success by more than ten percentage points below A1 (Table~\ref{tab:supp_worse}). Robustness to missing touch therefore does not imply robustness to other faults.

\subsection{Discussion}
\label{sec:reliance}

\paragraph{A small drop can reflect limited reliance on touch.}
$N_0$-VTLA has the smallest $\mathrm{mRD}$ (8.5\%). With its tactile input removed entirely, its success rate falls from 80.9\% to 76.0\%, and five of its seven tasks change by at most two percentage points (Table~\ref{tab:task_fault_detail}). Grasp Classify is a tactile discrimination task, yet $N_0$-VTLA still reaches 98\% without touch.

\paragraph{Degradation grows with reliance on touch.}
We use the relative drop under A1 as a proxy for reliance. Across 29 model--task pairs, the ten pairs that lose at least 30\% under A1 lose 29.2\% on average under the nine faults that retain contact information. The 14 pairs that lose less than 10\% under A1 lose only 7.6\% under those faults (Spearman $\rho=0.66$ across all pairs, Tables~\ref{tab:supp_pairs} and~\ref{tab:reliance_groups}).

\paragraph{Does touch mainly indicate whether contact occurs?}
On Lift Can and Lift Bottle, $N_0$-TWAM's success falls from 93\% and 58\% to zero without touch. Delaying both tactile streams by 1.6--2.8\,s leaves success at 91\% and 55\%. Exchanging the two fingers' images leaves it at 92\% and 56\%. For these two tasks, the presence of a contact signal appears to matter more than its precise timing or which finger reports it.

On Lift Bottle, $N_0$-TWAM loses only 7.9\% on average under the nine distortions despite failing every episode without touch. FTP-1 loses 7.2\% without touch and 27.0\% under distortion. A policy can rely heavily on touch and still tolerate substantial changes to the signal.

\FloatBarrier
\begingroup
\section{Conclusion}
\label{sec:conclusion}

We presented \method, a tactile robustness benchmark for vision-tactile manipulation. Across four models, 14 tactile faults reduce average success by 8.5--41.2\% in relative terms, with worst-case drops 1.6--3.7 times the mean. Unreliable touch may no longer be beneficial, sensitivity to fault types differs across models, and degradation concentrates in specific tasks. Evaluation under ideal tactile conditions alone therefore cannot reflect model reliability.

Among the models we evaluated, those with smaller average drops also tend to rely less on touch. Using touch fully while remaining robust to its failures is still an open problem. \method{} measures both aspects and can be used to track progress in this direction.

\paragraph{Limitations and Future Work.}
\method{} currently targets vision-based tactile sensors in simulation, with one strong setting per fault. These settings measure sensitivity and give no estimate of fault frequency in deployment. Even on shared tasks, the models differ in training, camera inputs, and control rates. Future work should extend the benchmark to other sensor types and fault strengths.

\titlespacing*{\section}{0pt}{8pt}{3pt}
\section*{LLM Usage Statement}
We used OpenAI Codex to assist with drafting, translating, and revising. Its assistance included suggesting wording, organizing paragraphs, and preparing preliminary text for author revision. The authors reviewed and verified the resulting content and take full responsibility for the final manuscript.
\par\endgroup

\clearpage
\linespread{1}\selectfont
\renewcommand{\runningtitle}{References}
\pdfbookmark[1]{References}{reportrefs}
\bibliographystyle{unsrtnat}
\bibliography{references,cvpr_fault_refs}

\clearpage
\appendix
\renewcommand{\runningtitle}{Appendix A\enspace /\enspace Benchmark and Evaluation Details}
\setcounter{table}{0}
\setcounter{figure}{0}
\setcounter{equation}{0}
\renewcommand{\thetable}{S\arabic{table}}
\renewcommand{\thefigure}{S\arabic{figure}}
\renewcommand{\theequation}{S\arabic{equation}}
\renewcommand{\theHtable}{supp.\arabic{table}}
\renewcommand{\theHfigure}{supp.\arabic{figure}}
\renewcommand{\theHequation}{supp.\arabic{equation}}
\begingroup
\fontsize{10.5}{12.1}\selectfont
\setlength{\parskip}{2.4pt}
\titlespacing*{\subsection}{0pt}{8pt}{3pt}
\titlespacing*{\subsubsection}{0pt}{8pt}{3pt}
\titlespacing*{\paragraph}{0pt}{3.5pt}{0.6em}
\pdfbookmark[1]{Appendices}{supplement}
{\sffamily\bfseries\fontsize{17}{20}\selectfont\color{reportblue}Appendices\par}
\begingroup
\small
\begin{itemize}[leftmargin=1.3em,topsep=2pt,itemsep=1pt]
  \item \textbf{\hyperref[supp:details]{Appendix A. Benchmark and Evaluation Details.}}
  Tasks, sensor faults, model inputs, evaluation protocol and implementation.
  \item \textbf{\hyperref[supp:results]{Appendix B. Detailed Results.}}
  Full results by \hyperref[tab:fault_success]{fault} and \hyperref[tab:task_fault_detail]{task}, plus \hyperref[tab:supp_pairs]{reliance estimates}.
  \item \textbf{\hyperref[supp:visualizations]{Appendix C. Fault Visualizations.}}
  Offline replays of the 14 faults across the eight manipulation tasks.
\end{itemize}
\endgroup

\section{Benchmark and Evaluation Details}
\label{supp:details}

This section provides the details behind Secs.~\ref{sec:formulation} and~\ref{sec:benchmark}.

\begin{table}[H]
  \centering
  \caption{\textbf{The eight manipulation tasks.} Descriptions and categories follow UniVTAC~\citep{chen2026univtacunifiedsimulationplatform}.}
  \label{tab:supp_tasks}
  \ReportTable{4.2}{1.08}
  \begin{tabularx}{\linewidth}{@{}ll>{\raggedright\arraybackslash}X@{}}
    \toprule
    \textbf{Task} & \textbf{Category} & \textbf{Description} \\
    \midrule
    Insert HDMI & Contact-rich interaction & An HDMI connector held by the robot starts with a random rotational offset. The robot corrects the misalignment and inserts the connector into a fixed port. \\
    \addlinespace[1.1pt]
    Insert Hole & Contact-rich interaction & A cube contains an inclined hole oriented at $60^\circ$ or $120^\circ$. The robot explores the hole through contact, infers its orientation, and inserts a test tube. \\
    \addlinespace[1.1pt]
    Insert Tube & Contact-rich interaction & A hole of diameter 2.05\,cm lies on an inclined surface. Starting near the hole center, the robot inserts a test tube of diameter 2.0\,cm through the narrow clearance. \\
    \addlinespace[1.1pt]
    Grasp Classify & Shape perception & Two cylindrical objects look alike but differ in surface texture. The robot identifies the object by touch and places it in the goal region of its class. \\
    \addlinespace[1.1pt]
    Lift Can & Pose reasoning & One of three cans, with a diameter of 4, 5, or 6\,cm, lies horizontally on the ground. The robot grasps the can and lifts it vertically without slippage. \\
    \addlinespace[1.1pt]
    Lift Bottle & Pose reasoning & A bottle lies on the ground facing a vertical wall. The robot grasps the bottle and lifts it vertically while keeping its base within 5\,cm of the wall. \\
    \addlinespace[1.1pt]
    Pull Out Key & Contact-rich interaction & A key sits in a slot with a random rotation. The robot rotates the key until it meets mechanical resistance and then extracts it along the slot direction. \\
    \addlinespace[1.1pt]
    Put Bottle in Shelf & Pose reasoning & A bottle stands upright in front of a shelf. The robot grasps the bottle and places it inside the shelf cavity. \\
    \bottomrule
  \end{tabularx}
\end{table}
\subsection{Tasks}
\label{supp:tasks}

\method uses the eight manipulation tasks of UniVTAC~\citep{chen2026univtacunifiedsimulationplatform}. The tasks are simulated in Isaac Sim. A Franka Panda arm with a GelSight Mini sensor on each fingertip manipulates the objects. At every step the simulator provides a head-camera and a wrist-camera image, each of $480\times270$ pixels, and one tactile image per finger. Table~\ref{tab:supp_tasks} describes the tasks and lists their UniVTAC categories: pose reasoning, shape perception, or contact-rich interaction. Figure~\ref{fig:operator_inventory} shows the scenes, and Figures~\ref{fig:supp_task_insert_hdmi}--\ref{fig:supp_task_put_bottle_in_shelf} follow one episode of each task. The quantities that vary between episodes, such as the key rotation, the hole orientation, or the can diameter, are set by the episode seed (Sec.~\ref{supp:protocol}).

\newcommand{\rtxAone}{\widetilde X_t=\varnothing}
\newcommand{\rtxAtwo}{\widetilde X_t=\varnothing,\ t\in\mathcal E}
\newcommand{\rtxFone}{\widetilde X_t=(m_t\,g)\odot X_t+o}
\newcommand{\rtxFtwo}{\widetilde X_t=B+\lambda_t\,R_t}
\newcommand{\rtxFthree}{\widetilde X_t=X_t+M_t\,d}
\newcommand{\rtxFfour}{\widetilde X_t(p)=0,\ p\in\Omega_t}
\newcommand{\rtxFfive}{\widetilde X_t(p)=X_t(p-A_t\,\psi(p)\,e_t)}
\newcommand{\rtxFsixbar}{\bar H_t=(1-\sigma)\,H_{\mathrm f,t}+\sigma\,H_{\mathrm s,t}}
\newcommand{\rtxFsixmix}{\widetilde X_t=B+(1-\mu)\,R_t+\mu\,\bar H_t}
\newcommand{\rtxFseven}{\widetilde X_t=(1-b_t)\,X_t+b_t\,P}
\newcommand{\rtxTone}{\widetilde X_t=X_{t-k_t}}
\newcommand{\rtxTtwo}{\widetilde X_t=X_{t_h-1}}
\newcommand{\rtxTthreeL}{\widetilde X_t^L=X_t^L}
\newcommand{\rtxTthreeR}{\widetilde X_t^R=X_{t-k_t}^R}
\newcommand{\rtxCone}{(\widetilde X_t^L,\widetilde X_t^R)=(X_t^R,X_t^L)}
\newcommand{\rtxCtwo}{\widetilde X_t(p)=X_t(p')}
\subsection{Fault Definitions}
\label{supp:faults}

Figures~\ref{fig:image_operators} and~\ref{fig:frame_delivery} illustrate how the 14 faults transform tactile observations or select frames for delivery. Here we give the definitions in the order of the four dimensions in Table~\ref{tab:fault_taxonomy}. Table~\ref{tab:supp_settings} lists the settings used in closed-loop evaluation.

\paragraph{Notation.}
We write $X_t^s$ for the clean tactile image of finger $s\in\{L,R\}$ at the $t$-th observation of an episode, counted from $t=0$ and with pixel values in $[0,1]$, and $\widetilde X_t^s$ for the image delivered to the model. The image is 320 pixels wide and 240 pixels high, and $\delta$ is the time between two consecutive observations. The image of a finger when nothing touches it is $B^s$; it does not contain the markers. We call $R_t^s=X_t^s-B^s$ the contact response; it contains the change caused by contact as well as the markers. The formulas below hold for each finger, and we write the finger index only where the two fingers are treated differently. All operations on images and maps are pixel-wise. A pixel is denoted by $p$, the image center by $c$, and the length of the shorter image side by $D$. The function $S(z)=3z^2-2z^3$ is a smooth step, with $z$ first clipped to $[0,1]$. Every fault that alters the image ends by clipping the pixel values to $[0,1]$ and quantizing them to 8 bits, a step the formulas do not repeat. A finger is considered in contact from the moment its gel is indented by 0.8\,mm until the indentation falls below 0.3\,mm. Every fault starts at the second observation, $t=1$. Unless stated otherwise, it acts on both fingers.

\paragraph{Variation over time.}
Some quantities change during an episode, in one of two ways. The first is alternation: a quantity moves back and forth between a low and a high value. The time it stays at each value and the time it takes to move between the two are drawn uniformly from fixed ranges, and $S$ joins the values smoothly.

\Needspace{8\baselineskip}
The second is contact following: a quantity grows and shrinks with the contact on the finger. Let $u_t\in[0,1]$ be the normalized mean magnitude of the contact response around the center of the fault, with $u_t=0$ while the finger is not in contact. A state $s_t$, which is zero when the fault starts, then follows $u_t$:
\begin{equation}
  s_t=s_{t-1}+\big(1-e^{-\delta/\tau}\big)\,(u_t-s_{t-1}).
  \label{eq:supp_follow}
\end{equation}
The time constant $\tau$ takes a rise value during contact and a fall value otherwise. The state is computed separately for each finger. Table~\ref{tab:supp_settings} states which of the two each quantity follows, with its ranges and time constants.

\begin{table}[!t]
  \centering
  \caption{\textbf{Settings of the 14 faults.} Symbols follow Sec.~\ref{supp:faults}. For a quantity that alternates, each value is given with the time it is held. The last column states how the fault varies during an episode.}
  \label{tab:supp_settings}
  \ReportTable{4.3}{1.08}
  \begin{tabularx}{\linewidth}{@{}l>{\raggedright\arraybackslash}X>{\raggedright\arraybackslash}p{.228\linewidth}@{}}
    \toprule
    \textbf{Fault} & \textbf{Setting} & \textbf{Variation} \\
    \midrule
    \textcolor{rtdimA}{\textbf{A1}}: Stream Absence & All frames withheld & Fixed \\
    \textcolor{rtdimA}{\textbf{A2}}: Frame Erasure & 85\% of the frames erased; short bursts of 0.13--0.23\,s and long bursts of 0.40--0.60\,s; 0.03--0.05\,s of delivery between two bursts & Bursts drawn before the episode \\
    \midrule[.25pt]
    \textcolor{rtdimF}{\textbf{F1}}: Global Response Drift & $g=(0.04,\,0.12,\,0.30)$; $o=(0,\,0.01,\,-0.03)$; blended in over 0.1\,s; $m_t$ alternates between 0.42--0.52 (held 2--4\,s) and 0.87--1 (held 0.5--1\,s), with transitions of 0.1--0.4\,s & $m_t$ alternates \\
    \textcolor{rtdimF}{\textbf{F2}}: Spatial Sensitivity Attenuation & $r_c=0.36$; $r_s=0.48$; $\gamma=0.005$; ring from $r_s$ to $r_o=0.59$; $q_t$ rises with a time constant of 0.20\,s and falls with 1.25\,s & $q_t$ follows contact \\
    \textcolor{rtdimF}{\textbf{F3}}: Persistent Surface Artifact & $d=(0.48,\,-0.28,\,0.18)$; band sized to cover 85\% of the clean contact response of the task, which is 46--80\% of the image; bulge of at most 10\% of the image area, growing with a time constant of 0.08\,s and receding with 0.90\,s & Band fixed; bulge follows contact \\
    \textcolor{rtdimF}{\textbf{F4}}: Local Nonresponsive Patch & $a_t$ alternates between 50\% (held 0.1--0.2\,s) and 90\% (held 0.4--0.8\,s), with transitions of 0.25--0.45\,s & $a_t$ alternates, separately for each finger \\
    \textcolor{rtdimF}{\textbf{F5}}: Contact Shape Distortion & $r=0.48$; $A_t=0.2\,D\,\nu_t\,(1+0.35\,s_t)$; rise with a time constant of 0.12\,s and fall with 0.60\,s & Follows contact; applied during contact only \\
    \textcolor{rtdimF}{\textbf{F6}}: Residual Imprint & $\mu=0.97$; $\sigma=0.35$; $\tau^{\mathrm{rise}}=0.075$\,s; $\tau^{\mathrm{rec}}_{\mathrm f}=1.2$\,s; $\tau^{\mathrm{rec}}_{\mathrm s}=2.4$\,s & Memory with a fast rise and a slow recovery \\
    \textcolor{rtdimF}{\textbf{F7}}: High-Load Saturation & $\kappa=0.002$; $\omega=0.002$; $\eta=0.15$ & Applied during contact only \\
    \midrule[.25pt]
    \textcolor{rtdimT}{\textbf{T1}}: Fixed Latency & $\tau_0=1.6$\,s; $\Delta\tau=1.2$\,s; rise over 1.2--1.8\,s, stay for 0.4--0.6\,s, return over 0.6--1.0\,s & Delay rises, stays, and returns in cycles \\
    \textcolor{rtdimT}{\textbf{T2}}: Sample and Hold & Short holds of 1.2--1.4\,s and long holds of 2.2--2.4\,s; 0.07--0.2\,s of live delivery between two holds & Short and long holds take turns \\
    \textcolor{rtdimT}{\textbf{T3}}: Cross-Sensor Skew & As Fixed Latency, on the right finger only & As Fixed Latency \\
    \midrule[.25pt]
    \textcolor{rtdimC}{\textbf{C1}}: Sensor Identity Swap & Images of the two fingers exchanged & Fixed \\
    \textcolor{rtdimC}{\textbf{C2}}: Frame Misregistration & Horizontal offset of 96 pixels, 30\% of the image width; vertical slip of $\pm$(32--44) pixels, 13--18\% of the image height; angle of $\pm$(4--8)$^\circ$; transitions of 0.15--0.30\,s; each position held for 0.35--0.80\,s & Slip and angle jump between held positions \\
    \bottomrule
  \end{tabularx}
\end{table}

\subsubsection{Observation Availability}
\label{supp:faults_availability}

\paragraph{A1: Stream Absence.}
A vision-based tactile sensor is a camera inside the fingertip, and its images reach the host over a data link. Transmission slows down as more sensors are connected~\citep{wang2024largescale}. Once the link is interrupted, the model receives no further tactile image: $\rtxAone$ (Figure~\ref{fig:frame_delivery}).
Here $\varnothing$ marks a frame that is not delivered. The model reads it as an all-zero image.

\Needspace{7\baselineskip}
\paragraph{A2: Frame Erasure.}
A link that still works can lose frames in bursts. Robustness benchmarks for driving perception treat dropped camera frames as a sensor fault~\citep{xie2023robobevrobustbirdseye,yu2023benchmarkinglidarcamera}, and a tactile sensor relies on the same kind of camera and link. We withhold part of the frames in bursts. The withheld observations form a set $\mathcal E$, so that $\rtxAtwo$, and every other image is delivered unchanged (Figure~\ref{fig:frame_delivery}). The set $\mathcal E$ covers 85\% of the episode and is made of bursts of 0.13--0.60\,s.

\begingroup
\setlength{\abovedisplayskip}{5pt plus 2pt minus 2pt}
\setlength{\belowdisplayskip}{5pt plus 2pt minus 2pt}
\subsubsection{Signal Fidelity}
\label{supp:faults_fidelity}

\paragraph{F1: Global Response Drift.}
The illumination inside the sensor dims with use. In the GelSlim durability test of more than 3{,}000 grasps, the mean brightness of the image dropped slowly throughout~\citep{donlon2018gelslim}. For the model, the whole tactile image becomes darker and shifts in color, and the contact response weakens with it. We describe this change with a per-channel gain $g$ and offset $o$:
\begin{equation}
  \rtxFone .
  \label{eq:supp_f1}
\end{equation}
Here $m_t\leq1$ is a factor that alternates between two values (Figure~\ref{fig:image_operators}, F1).

\Needspace{9\baselineskip}
\paragraph{F2: Spatial Sensitivity Attenuation.}
The elastomer does not wear evenly. In the GelSlim test, the center and the distal end of the pad touched objects most often and wore the most, and the signal strength dropped markedly after about 1{,}750 grasps~\citep{donlon2018gelslim}. A worn region is no longer sensitive to contact, and the image there stays close to its no-contact appearance. We remove the contact response inside a disk at the image center:
\begin{equation}
  \begin{aligned}
    &\rtxFtwo ,\\
    &\lambda_t=1-w-(1-\gamma)\,q_t\,\varphi .
  \end{aligned}
  \label{eq:supp_f2}
\end{equation}
Let $\rho(p)=\lVert p-c\rVert/D$. The weight $w$ equals 1 for $\rho\leq r_c$ and falls to 0 along a cosine between $r_c$ and $r_s$. Inside the disk the image therefore returns to $B$, and the markers disappear with the response (Figure~\ref{fig:image_operators}, F2). During contact the affected area grows outward by a ring from $r_s$ to $r_o$. Its profile $\varphi=\sin^2\!\big(\pi(\rho-r_s)/(r_o-r_s)\big)$ is zero at both edges of the ring and one in the middle, where the response can drop to a fraction $\gamma$ of its value. The strength $q_t\in[0,1]$ of the ring follows contact.

\paragraph{F3: Persistent Surface Artifact.}
The elastomer can tear or be punctured, and the coating on its surface can rub off. In the abrasion test of DIGIT, two earlier gels showed large tears after five abrasion cycles and could no longer be used~\citep{lambeta2020digit}. Tests under compression, shear, and abrasion also revealed punctures and tears in silicone~\citep{davis2025polyurethane}. The damage stays on the sensing surface whether or not there is contact, and it appears in the image as a discolored region at a fixed place:
\begin{equation}
  \rtxFthree .
  \label{eq:supp_f3}
\end{equation}
The mask $M_t\in\{0,1\}$ marks the damaged region and $d$ is its color offset (Figure~\ref{fig:image_operators}, F3). The region is a band across the image. Its position and width are set in advance for each task and finger so that it covers 85\% of the clean contact response of the task, which makes it 46--80\% of the image, and they stay fixed for the whole episode. During contact the boundary of the band bulges in the direction in which the contact moves. The bulge adds at most 10\% of the image area, and its size follows contact.

\paragraph{F4: Local Nonresponsive Patch.}
Heavier damage to the coating leaves dead spots that do not respond to contact at all. By 3{,}300 grasps the GelSlim test showed worn-through areas, and a cluster of dead spots can only be fixed by replacing the gel~\citep{donlon2018gelslim}. We set a rectangle in the middle of the image to black:
\begin{equation}
  \rtxFfour .
  \label{eq:supp_f4}
\end{equation}
Outside $\Omega_t$ the image is unchanged. The patch $\Omega_t$ is centered on the image and has its aspect ratio. The fraction of the image it covers, $a_t$, alternates between 50\% and 90\%. Figure~\ref{fig:image_operators} shows it at 50\%, with the dashed frame at 90\%.

\paragraph{F5: Contact Shape Distortion.}
Fine particles trapped between the sensing surface and the object change the contact shape that the sensor sees, as the Digger Finger encountered in granular media~\citep{patel2021diggerfinger}. While the finger is in contact, we stretch the image locally:
\begin{equation}
  \begin{aligned}
    &\psi(p)=\max\!\Big(0,\,1-\frac{\lVert p-c\rVert^2}{(rD)^2}\Big)^{3/2},\\
    &\rtxFfive .
  \end{aligned}
  \label{eq:supp_f5}
\end{equation}
The image is sampled with bilinear interpolation. The displacement is largest at the image center and falls smoothly to zero at distance $rD$ (Figure~\ref{fig:image_operators}, F5). The fault is applied only while the finger is in contact, and the image returns to normal as soon as contact ends. During contact the magnitude is
\begin{equation}
  A_t=0.2\,D\,\nu_t\,(1+0.35\,s_t),
  \label{eq:supp_f5_amplitude}
\end{equation}
where $s_t$ follows contact, and $\nu_t$ follows in the same way a target that is 1 during contact and 0 otherwise. The direction $e_t$ is the direction in which the contact moves across the image, smoothed with a time constant of 0.12\,s.

\paragraph{F6: Residual Imprint.}
The response of the elastomer shows hysteresis and depends on its loading history~\citep{dang2026hydroshear}. After the load is removed, the earlier contact remains visible in the image for a while. We make the image retain past contact responses. Two memories, a fast one $H_{\mathrm f,t}$ and a slow one $H_{\mathrm s,t}$, follow the contact response. For $j\in\{\mathrm f,\mathrm s\}$,
\begin{equation}
  \begin{aligned}
    H_{j,t}&=\beta_{j,t}\,H_{j,t-1}+(1-\beta_{j,t})\,R_t,\\
    \beta_{j,t}&=\exp(-\delta/\tau_{j,t}).
  \end{aligned}
  \label{eq:supp_f6_memory}
\end{equation}
At a pixel where the current response is stronger than the memory, $\tau_{j,t}$ takes a short value $\tau^{\mathrm{rise}}$. Elsewhere it takes a longer value $\tau^{\mathrm{rec}}_j$. An imprint therefore appears quickly and fades slowly (Figure~\ref{fig:image_operators}, F6). The delivered image mixes the current response with the two memories:
\begin{equation}
  \begin{aligned}
    &\rtxFsixbar ,\\
    &\rtxFsixmix .
  \end{aligned}
  \label{eq:supp_f6}
\end{equation}
Both memories accumulate from the first observation of the episode.

\paragraph{F7: High-Load Saturation.}
Under a heavy load the elastomer cannot deform further. The image stops changing as the force grows, and the signal saturates~\citep{davis2025polyurethane}. The saturated area turns into a uniform bright region in which the details of the contact are lost. Where the contact response exceeds a knee $\kappa$, we replace the image with a fixed plateau image $P$:
\begin{equation}
  \begin{aligned}
    &b_t=S\big((\lVert\bar R_t\rVert-\kappa)/\omega\big),\\
    &\rtxFseven ,\\
    &P=B+\eta\,(\mathbf 1-B).
  \end{aligned}
  \label{eq:supp_f7}
\end{equation}
Here $\bar R_t$ is the contact response with the markers filled in from the surrounding pixels, and $\omega$ is the width of the transition. This fault acts only while the finger is in contact. The knee $\kappa$ is set very low, so during contact nearly every pixel exceeds it. The whole image, markers included, is then replaced by the plateau image $P$, and only scattered pixels keep their value (Figure~\ref{fig:image_operators}, F7). The image still shows that the finger is in contact, but not where or how.

\subsubsection{Temporal Integrity}
\label{supp:faults_temporal}

\paragraph{T1: Fixed Latency.}
A tactile image passes through the camera, the link, and processing before it reaches the model, and the temporal resolution of optical tactile sensors is limited to begin with~\citep{funk2024evetac}. When processing falls behind acquisition, images queue up and the delay grows, and it falls again once the queue drains. Both fingers deliver the image from $k_t$ observations earlier:
\begin{equation}
  \rtxTone .
  \label{eq:supp_t1}
\end{equation}
The two fingers share one delay, which varies between $\tau_0=1.6$\,s and $\tau_0+\Delta\tau=2.8$\,s (Figure~\ref{fig:frame_delivery}). The index offset $k_t$ is this delay counted in observations, and for $t<k_t$ the first frame is delivered.

\paragraph{T2: Sample and Hold.}
When the stream stalls, the receiver only has the last frame it received and keeps treating it as the current observation~\citep{yu2023benchmarkinglidarcamera}. The tactile image stays on the frame before the stall until the stream resumes. During a hold that starts at observation $t_h$,
\begin{equation}
  \rtxTtwo ,
  \label{eq:supp_t2}
\end{equation}
and outside a hold the current image is delivered.
Holds of 1.2--2.4\,s follow one another, with a short stretch of live delivery between two holds (Figure~\ref{fig:frame_delivery}).

\paragraph{T3: Cross-Sensor Skew.}
Tactile sensors acquire their images independently and are often not synchronized with one another. In a multi-sensor grasping experiment, introducing a synchronization error in one sensor caused the grasp force to exceed its target~\citep{wang2024largescale}. We delay the right finger only and keep the left finger live: $\rtxTthreeL$ and $\rtxTthreeR$ (Figure~\ref{fig:frame_delivery}).
The delay $k_t$ varies as in Fixed Latency.

\endgroup
\subsubsection{Contextual Consistency}
\label{supp:faults_contextual}

\paragraph{C1: Sensor Identity Swap.}
Each finger carries its own sensor, and each image reaches the host through its own channel. If the wiring or the configuration is reversed, the image of the left finger arrives on the channel of the right finger. Sensors of the same model already differ noticeably from one another~\citep{lambeta2020digit}, and the model now receives an image that looks normal yet comes from the other finger. We exchange the images of the two fingers for the whole episode: $\rtxCone$ (Figure~\ref{fig:image_operators}, C1).

\paragraph{C2: Frame Misregistration.}
Every pixel of a tactile image corresponds to a fixed location on the sensing surface, and calibration provides this correspondence. GelSlim images need a perspective correction from the start, and deformation of the hardware during use makes the calibration drift~\citep{donlon2018gelslim}. When the mounting of a sensor loosens, the image shifts as a whole from its calibrated position and occasionally slips and rotates. We rotate the image about its center by an angle $\theta_t$ and then translate it by $v_t$. With $p'=G(-\theta_t)\,(p-c-v_t)+c$,
\begin{equation}
  \rtxCtwo ,
  \label{eq:supp_c2}
\end{equation}
where $G(\theta)$ is the rotation by $\theta$ (Figure~\ref{fig:image_operators}, C2). The translation $v_t$ consists of a constant horizontal offset of 30\% of the image width and a slip in the vertical direction of 13--18\% of the image height. The slip and the angle jump to new values from time to time and stay at each for less than a second. Where $p'$ falls outside the image, the pixel is taken from $B$ and therefore shows no markers.

\subsection{Fault Injection}
\label{supp:injection}

Faults are applied online to the raw tactile images, with their timing defined in physical time (Sec.~\ref{sec:construction}). The schedule of a fault, which fixes when its events occur and how its quantities vary, is generated once from the fault seed (Sec.~\ref{supp:reproducibility}). For a given task and fault, the four models share this schedule in physical time, so differences between models do not come from different draws of the fault.

\subsection{Vision-Tactile Models}
\label{supp:models}

We evaluate four vision-tactile models (Sec.~\ref{sec:benchmark}), summarized in Table~\ref{tab:supp_models}. Each is connected to the benchmark through an adapter (Sec.~\ref{supp:implementation}), and the three language-conditioned models are given the instruction their checkpoint was trained with.

\paragraph{ACT.}
ACT~\citep{zhao2023act} is an imitation learning policy: a Transformer trained on demonstrations to predict a chunk of future actions. We use the UniVTAC implementation~\citep{chen2026univtacunifiedsimulationplatform}, which encodes the tactile images with the UniVTAC Encoder, a visuo-tactile encoder pretrained on simulated contact data; one policy is trained per task on 50 demonstrations. The policy takes the head-camera image, the two tactile images, and the robot's joint positions, and outputs joint positions. The no-tactile baseline in Sec.~\ref{sec:main_results} is UniVTAC's vision-only ACT: the same policy trained and evaluated without the tactile input, on the same eight tasks with 100 episodes each (per-task success rates in Table~\ref{tab:univtac_success}).

\Needspace{10\baselineskip}
\paragraph{FTP-1.}
FTP-1~\citep{yuan2026ftp1generalistfoundationtactile} is a tactile foundation policy built on $\pi_{0.5}$~\citep{intelligence2025pi05visionlanguageactionmodelopenworld}. It maps the signals of different tactile sensors to a shared set of tactile tokens and processes them with a tactile Transformer alongside the vision--language backbone; a flow-matching action expert attends to both. FTP-1 is pretrained on about 3{,}000 hours of tactile manipulation data from 21 sensors, and its authors fine-tune it on each of six UniVTAC tasks with 50 demonstrations. In addition to ACT's inputs, it takes a language instruction and, on Insert Tube and Lift Can, the wrist-camera image, and it outputs joint positions. Its no-tactile baseline is $\pi_{0.5}$ with matched pretraining~\citep[Appendix~F.1]{yuan2026ftp1generalistfoundationtactile}: $\pi_{0.5}$ is pretrained further without tactile input, on the robot trajectories and with the pretraining budget used for FTP-1, and reaches a mean success rate of 57.0\% on the same six UniVTAC tasks.

\Needspace{8\baselineskip}
\paragraph{$N_0$-TWAM.}
$N_0$-TWAM~\citep{neoteaiteam2026n0twamscalingtactilenativeworldaction} is a world--action model. A video diffusion Transformer with separate experts for video, touch, and action predicts the future camera and tactile images and, conditioned on them, the actions. The model is pretrained on large-scale visuo-tactile robot data and post-trained on the UniVTAC tasks. It takes the head- and wrist-camera images, the two tactile images, the end-effector pose, and a language instruction, and outputs a chunk of end-effector poses.

\Needspace{9\baselineskip}
\paragraph{$N_0$-VTLA.}
$N_0$-VTLA~\citep{neoteaiteam2026n0vtla} is a vision--tactile--language--action model that adds a tactile pathway to a $\pi_{0.5}$-style policy. Each tactile image is encoded as its difference from the image at the start of the episode. From these differences, a predictor produces latent tactile tokens that estimate how touch will change over the coming action chunk, and the action expert is conditioned on these tokens. The model takes the same inputs as $N_0$-TWAM, with joint positions as the robot state, and outputs a chunk of 50 joint positions.

\subsection{Task Coverage}
\label{supp:coverage}

ACT and $N_0$-TWAM cover all eight tasks. FTP-1 covers six, since no checkpoint is released for Insert HDMI and Grasp Classify, and $N_0$-VTLA is evaluated on seven, without Lift Bottle. This yields the 29 model--task pairs in Table~\ref{tab:task_fault_detail}. The five tasks common to all four policies form the shared comparison in Table~\ref{tab:main_results}.

\subsection{Evaluation Protocol}
\label{supp:protocol}

\paragraph{Conditions and episodes.}
For each of the 29 model--task pairs, we run 100 episodes per condition (Clean and 14 faults) following UniVTAC~\citep{chen2026univtacunifiedsimulationplatform}. All policies evaluated on a task share the same 100 initial-state seeds across all 15 conditions.

\paragraph{Time and action counts.}
We convert physical delays to observations at the tactile sampling rate. For $N_0$-VTLA, this rate is 60\,Hz, the action rate is 10\,Hz, and the model executes 50 actions per prediction (Table~\ref{tab:supp_models}).

\paragraph{Episode length and success.}
An episode lasts at most 300 actions, or 600 on Insert HDMI and 500 on Lift Bottle, and succeeds if it passes UniVTAC's success check for the task. The success rate of a condition is the fraction of its 100 episodes that succeed.

\subsection{Implementation}
\label{supp:implementation}

A model is connected through an adapter that converts simulator observations to the model's input format and executes the actions the model returns. Faults are applied before the adapter, on the raw tactile images, so adding a model requires only an adapter, and adding a fault or a task requires no change to the adapters.

\subsection{Reproducibility}
\label{supp:reproducibility}

Before each episode we draw the fault schedule from a fixed seed shared across models for that task. Given the same operator, setting (Appendix~\ref{supp:faults}), seed, and clean stream, the output is reproducible frame by frame. The operator uses only current and past observations. We record every tactile frame delivered to the policy.

\par
\clearpage
\renewcommand{\runningtitle}{Appendix B\enspace /\enspace Detailed Results}
\fontsize{10.5}{12.1}\selectfont
\setlength{\intextsep}{5pt plus 1pt minus 1pt}
\setlength{\parskip}{2.5pt}
\titlespacing*{\subsection}{0pt}{8pt}{3pt}
\titlespacing*{\paragraph}{0pt}{3pt}{0.6em}
\section{Detailed Results}
\label{supp:results}

Table~\ref{tab:fault_success} compares the same fault across policies. Table~\ref{tab:task_fault_detail} gives the underlying task-level rates. For the complementary view by task, see Table~\ref{tab:univtac_success} in the main text.

\begin{table}[H]
\centering
\caption{\textbf{Success and relative drop by fault (\%).} Each pair of columns gives the success rate (SR) and the relative drop from Clean (RD) on the model's supported tasks. Bold identifies the most harmful fault for each model. Each shaded row summarizes one fault dimension.}
\label{tab:fault_success}
\ReportTable{2.9}{1.08}
\begin{tabularx}{\linewidth}{l*{8}{>{\centering\arraybackslash}X}}
\toprule
 & \multicolumn{2}{c}{\textbf{ACT}} & \multicolumn{2}{c}{\textbf{FTP-1}} & \multicolumn{2}{c}{\textbf{$N_0$-TWAM}} & \multicolumn{2}{c}{\textbf{$N_0$-VTLA}}\\
\cmidrule(lr){2-3}\cmidrule(lr){4-5}\cmidrule(lr){6-7}\cmidrule(l){8-9}
\textbf{Condition} & SR $\uparrow$ & RD $\downarrow$ & SR $\uparrow$ & RD $\downarrow$ & SR $\uparrow$ & RD $\downarrow$ & SR $\uparrow$ & RD $\downarrow$\\
\midrule
\textbf{Clean} & 48.0 & -- & 66.7 & -- & 84.5 & -- & 80.9 & -- \\
\midrule[.25pt]
\textcolor{rtdimA}{\textbf{A1}}\enspace Stream Absence & \textbf{7.8} & \textbf{83.9} & 51.2 & 23.3 & \textbf{62.4} & \textbf{26.2} & 76.0 & 6.0 \\
\textcolor{rtdimA}{\textbf{A2}}\enspace Frame Erasure & 12.1 & 74.7 & 53.3 & 20.0 & 64.0 & 24.3 & 74.7 & 7.6 \\
\rowcolor{reportbackground}\emph{Availability mean} & 9.9 & 79.3 & 52.3 & 21.6 & 63.2 & 25.2 & 75.4 & 6.8 \\
\midrule[.25pt]
\textcolor{rtdimF}{\textbf{F1}}\enspace Global Response Drift & 16.5 & 65.6 & 51.7 & 22.5 & 63.9 & 24.4 & 70.6 & 12.7 \\
\textcolor{rtdimF}{\textbf{F2}}\enspace Spatial Sensitivity Attenuation & 37.9 & 21.1 & 44.8 & 32.8 & 82.4 & 2.5 & 77.7 & 3.9 \\
\textcolor{rtdimF}{\textbf{F3}}\enspace Persistent Surface Artifact & 14.4 & 70.1 & 54.0 & 19.0 & 63.6 & 24.7 & 76.6 & 5.3 \\
\textcolor{rtdimF}{\textbf{F4}}\enspace Local Nonresponsive Patch & 11.5 & 76.0 & 50.7 & 24.0 & 64.3 & 24.0 & 76.7 & 5.1 \\
\textcolor{rtdimF}{\textbf{F5}}\enspace Contact Shape Distortion & 42.1 & 12.2 & 61.5 & 7.8 & 81.6 & 3.4 & 72.3 & 10.6 \\
\textcolor{rtdimF}{\textbf{F6}}\enspace Residual Imprint & 30.5 & 36.5 & 53.3 & 20.0 & 82.1 & 2.8 & 77.6 & 4.1 \\
\textcolor{rtdimF}{\textbf{F7}}\enspace High-Load Saturation & 32.1 & 33.1 & \textbf{31.8} & \textbf{52.3} & 73.3 & 13.3 & 72.4 & 10.4 \\
\rowcolor{reportbackground}\emph{Fidelity mean} & 26.4 & 44.9 & 49.7 & 25.5 & 73.0 & 13.6 & 74.8 & 7.4 \\
\midrule[.25pt]
\textcolor{rtdimT}{\textbf{T1}}\enspace Fixed Latency & 35.8 & 25.5 & 39.8 & 40.3 & 82.0 & 3.0 & 71.4 & 11.7 \\
\textcolor{rtdimT}{\textbf{T2}}\enspace Sample and Hold & 34.1 & 28.9 & 44.2 & 33.8 & 78.5 & 7.1 & \textbf{69.6} & \textbf{14.0} \\
\textcolor{rtdimT}{\textbf{T3}}\enspace Cross-Sensor Skew & 39.1 & 18.5 & 50.7 & 24.0 & 82.5 & 2.4 & 70.7 & 12.5 \\
\rowcolor{reportbackground}\emph{Temporal mean} & 36.3 & 24.3 & 44.9 & 32.7 & 81.0 & 4.1 & 70.6 & 12.7 \\
\midrule[.25pt]
\textcolor{rtdimC}{\textbf{C1}}\enspace Sensor Identity Swap & 43.3 & 9.9 & 45.3 & 32.0 & 82.3 & 2.7 & 75.0 & 7.2 \\
\textcolor{rtdimC}{\textbf{C2}}\enspace Frame Misregistration & 38.0 & 20.8 & 49.3 & 26.0 & 82.4 & 2.5 & 74.3 & 8.1 \\
\rowcolor{reportbackground}\emph{Contextual mean} & 40.6 & 15.4 & 47.3 & 29.0 & 82.3 & 2.6 & 74.6 & 7.7 \\
\midrule[.25pt]
\textbf{All 14 faults} & 28.2 & 41.2 & 48.7 & 27.0 & 74.7 & 11.7 & 74.0 & 8.5 \\
\bottomrule
\end{tabularx}
\end{table}

\subsection{Fault Sensitivity Across Models}
\label{supp:across_models}

The five highest-loss faults for ACT and $N_0$-TWAM coincide (Figure~\ref{fig:supp_top5}). All five remove most or all of the contact signal. For FTP-1, High-Load Saturation, Fixed Latency, and Sample and Hold cause the largest losses. The six largest drops for $N_0$-VTLA fall between 10\% and 14\%.

Across all 14 faults, the Spearman rank correlation of the relative drops is 0.82 between ACT and $N_0$-TWAM. For FTP-1, the corresponding correlations are $-0.27$ with ACT and $-0.36$ with $N_0$-TWAM. For $N_0$-VTLA, they are $-0.30$ with ACT, $0.22$ with FTP-1, and $-0.02$ with $N_0$-TWAM.

\subsection{Contact Loss and Distortion by Task}
\label{supp:contact}

We group A1, A2, F1, F3, and F4 as contact loss because they remove most or all of the contact signal. The other nine faults distort the signal while preserving some contact information. This grouping cuts across the four dimensions in Table~\ref{tab:fault_success}.

\paragraph{Model averages.}
For each group of faults, we average success over a model's supported tasks and the faults in the group, then compute the relative drop from the Clean mean on those tasks. For contact loss and distortion, respectively, the drops are 74\% and 23\% for ACT, 22\% and 30\% for FTP-1, 25\% and 4\% for $N_0$-TWAM, and 7\% and 9\% for $N_0$-VTLA. The estimates in Table~\ref{tab:supp_pairs} instead use each pair's own Clean success rate.

\paragraph{Variation across FTP-1 tasks.}
FTP-1 loses more under distortion than under contact loss on Lift Bottle (27\% vs.\ 4\%), Pull Out Key (36\% vs.\ 17\%), and Put Bottle in Shelf (35\% vs.\ 15\%). On Pull Out Key its success rate falls from 36\% under A1 to 3\% under F7. Both groups harm FTP-1 on Insert Hole, with losses of 100\% under contact loss and 79\% under distortion.

\subsection{Results for Every Task and Fault}
\label{supp:overview}

\paragraph{Complete failures.}
Of the 33 conditions with no successful episode, 14 occur for ACT, 9 for FTP-1, 10 for $N_0$-TWAM, and none for $N_0$-VTLA. Grouping these conditions by fault gives 6 for A1, 6 for A2, 5 for F1, 6 for F3, and 6 for F4. Together these five faults account for 29 cases. Section~\ref{sec:task} groups the same 33 conditions by task. The two counts of 29 refer to overlapping subsets.

\clearpage
\begin{table}[H]
\centering
\definecolor{rtdrop}{HTML}{E0605A}
\caption{\textbf{Complete success rates (\%) for 29 Clean baselines and 406 fault conditions.} Darker cells indicate larger relative losses from the Clean value in the same column. Cls. denotes Grasp Classify and Bot. denotes Lift Bottle. The two panels list only supported tasks.}
\label{tab:task_fault_detail}
\ReportTable{0}{1.10}
\newcolumntype{Q}[1]{w{c}{#1\linewidth}}
\newcolumntype{U}{>{\raggedright\arraybackslash}m{.272\linewidth}@{\hspace{.006\linewidth}}%
  Q{.0635}Q{.0485}Q{.0495}Q{.0395}Q{.041}Q{.042}Q{.041}Q{.0515}@{\hspace{.013\linewidth}}}
\begin{tabular*}{\linewidth}{@{\extracolsep{\fill}}U Q{.058}Q{.059}Q{.051}Q{.052}Q{.051}Q{.0615}@{}}
\toprule
\multirow{2}{*}{\textbf{Fault}} & \multicolumn{8}{c}{\textbf{ACT}} & \multicolumn{6}{c}{\textbf{FTP-1}} \\
\cmidrule(lr){2-9}\cmidrule(lr){10-15}
 & HDMI & Hole & Tube & Cls. & Can & Bot. & Key & Shelf & Hole & Tube & Can & Bot. & Key & Shelf \\
\midrule
Clean & 28 & 24 & 56 & 99 & 29 & 71 & 46 & 31 & 64 & 79 & 65 & 97 & 48 & 47 \\
\midrule
A1: Stream Absence & \cellcolor{rtdrop!13}22 & \cellcolor{rtdrop!57}2 & \cellcolor{rtdrop!50}11 & \cellcolor{rtdrop!62}0 & \cellcolor{rtdrop!62}0 & \cellcolor{rtdrop!62}0 & \cellcolor{rtdrop!46}12 & \cellcolor{rtdrop!32}15 & \cellcolor{rtdrop!62}0 & 77 & \cellcolor{rtdrop!3}62 & \cellcolor{rtdrop!4}90 & \cellcolor{rtdrop!16}36 & \cellcolor{rtdrop!7}42 \\
A2: Frame Erasure & \cellcolor{rtdrop!13}22 & \cellcolor{rtdrop!57}2 & \cellcolor{rtdrop!46}14 & \cellcolor{rtdrop!62}0 & \cellcolor{rtdrop!62}0 & \cellcolor{rtdrop!62}0 & \cellcolor{rtdrop!13}36 & \cellcolor{rtdrop!16}23 & \cellcolor{rtdrop!62}0 & 77 & \cellcolor{rtdrop!4}61 & 95 & \cellcolor{rtdrop!9}41 & 46 \\
\addlinespace[1.5pt]
F1: Global Response Drift & \cellcolor{rtdrop!18}20 & \cellcolor{rtdrop!62}0 & \cellcolor{rtdrop!42}18 & \cellcolor{rtdrop!41}34 & \cellcolor{rtdrop!41}10 & \cellcolor{rtdrop!62}0 & \cellcolor{rtdrop!30}24 & \cellcolor{rtdrop!10}26 & \cellcolor{rtdrop!62}0 & 77 & 64 & \cellcolor{rtdrop!3}92 & \cellcolor{rtdrop!12}39 & \cellcolor{rtdrop!12}38 \\
F2: Spatial Sensitivity Attenuation & \cellcolor{rtdrop!16}21 & \cellcolor{rtdrop!31}12 & \cellcolor{rtdrop!6}51 & \cellcolor{rtdrop!20}67 & 28 & \cellcolor{rtdrop!17}51 & \cellcolor{rtdrop!3}44 & \cellcolor{rtdrop!4}29 & \cellcolor{rtdrop!56}6 & 77 & \cellcolor{rtdrop!4}61 & \cellcolor{rtdrop!17}71 & \cellcolor{rtdrop!43}15 & \cellcolor{rtdrop!11}39 \\
F3: Persistent Surface Artifact & \cellcolor{rtdrop!62}0 & \cellcolor{rtdrop!62}0 & \cellcolor{rtdrop!43}17 & \cellcolor{rtdrop!36}41 & \cellcolor{rtdrop!47}7 & \cellcolor{rtdrop!62}0 & \cellcolor{rtdrop!32}22 & \cellcolor{rtdrop!6}28 & \cellcolor{rtdrop!62}0 & 77 & \cellcolor{rtdrop!4}61 & 95 & \cellcolor{rtdrop!3}46 & \cellcolor{rtdrop!3}45 \\
F4: Local Nonresponsive Patch & \cellcolor{rtdrop!44}8 & \cellcolor{rtdrop!57}2 & \cellcolor{rtdrop!25}33 & \cellcolor{rtdrop!62}0 & \cellcolor{rtdrop!62}0 & \cellcolor{rtdrop!62}0 & \cellcolor{rtdrop!36}19 & 30 & \cellcolor{rtdrop!62}0 & 78 & 64 & 95 & \cellcolor{rtdrop!13}38 & \cellcolor{rtdrop!24}29 \\
F5: Contact Shape Distortion & \cellcolor{rtdrop!24}17 & \cellcolor{rtdrop!16}18 & 55 & 96 & \cellcolor{rtdrop!9}25 & \cellcolor{rtdrop!10}60 & \cellcolor{rtdrop!4}43 & \cellcolor{rtdrop!16}23 & \cellcolor{rtdrop!3}61 & 78 & \cellcolor{rtdrop!8}57 & 94 & \cellcolor{rtdrop!18}34 & \cellcolor{rtdrop!3}45 \\
F6: Residual Imprint & 27 & \cellcolor{rtdrop!57}2 & \cellcolor{rtdrop!9}48 & \cellcolor{rtdrop!10}83 & \cellcolor{rtdrop!45}8 & \cellcolor{rtdrop!45}20 & \cellcolor{rtdrop!4}43 & \cellcolor{rtdrop!36}13 & \cellcolor{rtdrop!46}17 & 77 & 64 & \cellcolor{rtdrop!6}87 & \cellcolor{rtdrop!4}45 & \cellcolor{rtdrop!22}30 \\
F7: High-Load Saturation & \cellcolor{rtdrop!49}6 & \cellcolor{rtdrop!28}13 & \cellcolor{rtdrop!10}47 & \cellcolor{rtdrop!19}68 & \cellcolor{rtdrop!17}21 & \cellcolor{rtdrop!25}42 & \cellcolor{rtdrop!3}44 & \cellcolor{rtdrop!30}16 & \cellcolor{rtdrop!62}0 & 78 & 63 & \cellcolor{rtdrop!47}24 & \cellcolor{rtdrop!58}3 & \cellcolor{rtdrop!32}23 \\
\addlinespace[1.5pt]
T1: Fixed Latency & \cellcolor{rtdrop!22}18 & \cellcolor{rtdrop!49}5 & 55 & 96 & \cellcolor{rtdrop!28}16 & \cellcolor{rtdrop!31}36 & \cellcolor{rtdrop!3}44 & \cellcolor{rtdrop!30}16 & \cellcolor{rtdrop!62}0 & 76 & \cellcolor{rtdrop!12}52 & \cellcolor{rtdrop!17}70 & \cellcolor{rtdrop!28}26 & \cellcolor{rtdrop!42}15 \\
T2: Sample and Hold & \cellcolor{rtdrop!18}20 & \cellcolor{rtdrop!46}6 & \cellcolor{rtdrop!3}53 & 96 & \cellcolor{rtdrop!38}11 & \cellcolor{rtdrop!45}19 & \cellcolor{rtdrop!3}44 & \cellcolor{rtdrop!14}24 & \cellcolor{rtdrop!62}0 & 77 & \cellcolor{rtdrop!14}50 & \cellcolor{rtdrop!5}89 & \cellcolor{rtdrop!26}28 & \cellcolor{rtdrop!34}21 \\
T3: Cross-Sensor Skew & \cellcolor{rtdrop!4}26 & \cellcolor{rtdrop!10}20 & \cellcolor{rtdrop!3}53 & 96 & \cellcolor{rtdrop!51}5 & \cellcolor{rtdrop!19}49 & 45 & \cellcolor{rtdrop!24}19 & \cellcolor{rtdrop!53}9 & 78 & \cellcolor{rtdrop!16}48 & \cellcolor{rtdrop!5}89 & \cellcolor{rtdrop!4}45 & \cellcolor{rtdrop!16}35 \\
\addlinespace[1.5pt]
C1: Sensor Identity Swap & \cellcolor{rtdrop!7}25 & \cellcolor{rtdrop!3}23 & 55 & 97 & \cellcolor{rtdrop!11}24 & \cellcolor{rtdrop!3}67 & \cellcolor{rtdrop!3}44 & \cellcolor{rtdrop!40}11 & \cellcolor{rtdrop!62}0 & 77 & \cellcolor{rtdrop!3}62 & \cellcolor{rtdrop!21}64 & \cellcolor{rtdrop!16}36 & \cellcolor{rtdrop!18}33 \\
C2: Frame Misregistration & \cellcolor{rtdrop!22}18 & \cellcolor{rtdrop!57}2 & \cellcolor{rtdrop!8}49 & 98 & \cellcolor{rtdrop!6}26 & \cellcolor{rtdrop!12}57 & \cellcolor{rtdrop!4}43 & \cellcolor{rtdrop!40}11 & \cellcolor{rtdrop!37}26 & 77 & \cellcolor{rtdrop!3}62 & \cellcolor{rtdrop!31}49 & \cellcolor{rtdrop!3}46 & \cellcolor{rtdrop!15}36 \\
\bottomrule
\end{tabular*}
\par\vspace{8pt}
\begin{tabular*}{\linewidth}{@{\extracolsep{\fill}}U Q{.063}Q{.048}Q{.049}Q{.040}Q{.041}Q{.041}Q{.0505}@{}}
\toprule
\multirow{2}{*}{\textbf{Fault}} & \multicolumn{8}{c}{\textbf{$N_0$-TWAM}} & \multicolumn{7}{c}{\textbf{$N_0$-VTLA}} \\
\cmidrule(lr){2-9}\cmidrule(lr){10-16}
 & HDMI & Hole & Tube & Cls. & Can & Bot. & Key & Shelf & HDMI & Hole & Tube & Cls. & Can & Key & Shelf \\
\midrule
Clean & 68 & 99 & 98 & 94 & 93 & 58 & 79 & 87 & 25 & 95 & 99 & 100 & 88 & 99 & 60 \\
\midrule
A1: Stream Absence & \cellcolor{rtdrop!9}58 & 97 & 95 & 91 & \cellcolor{rtdrop!62}0 & \cellcolor{rtdrop!62}0 & 79 & \cellcolor{rtdrop!6}79 & 24 & 94 & \cellcolor{rtdrop!5}91 & 98 & 87 & \cellcolor{rtdrop!12}80 & 58 \\
A2: Frame Erasure & \cellcolor{rtdrop!3}65 & 97 & 96 & 93 & \cellcolor{rtdrop!62}0 & \cellcolor{rtdrop!62}0 & \cellcolor{rtdrop!3}75 & 86 & \cellcolor{rtdrop!7}22 & 93 & \cellcolor{rtdrop!4}92 & 98 & \cellcolor{rtdrop!14}68 & \cellcolor{rtdrop!4}93 & \cellcolor{rtdrop!3}57 \\
\addlinespace[1.5pt]
F1: Global Response Drift & 66 & 96 & 95 & 91 & \cellcolor{rtdrop!62}0 & \cellcolor{rtdrop!62}0 & 78 & 85 & \cellcolor{rtdrop!5}23 & 94 & \cellcolor{rtdrop!5}91 & 98 & \cellcolor{rtdrop!11}72 & \cellcolor{rtdrop!25}59 & \cellcolor{rtdrop!3}57 \\
F2: Spatial Sensitivity Attenuation & 66 & 98 & 95 & 91 & 92 & 56 & 77 & 84 & 24 & 94 & 97 & 98 & \cellcolor{rtdrop!7}78 & \cellcolor{rtdrop!3}95 & 58 \\
F3: Persistent Surface Artifact & \cellcolor{rtdrop!3}65 & 97 & 96 & 93 & \cellcolor{rtdrop!62}0 & \cellcolor{rtdrop!62}0 & \cellcolor{rtdrop!4}74 & 84 & \cellcolor{rtdrop!5}23 & 94 & 97 & 99 & \cellcolor{rtdrop!5}81 & \cellcolor{rtdrop!10}83 & 59 \\
F4: Local Nonresponsive Patch & 66 & 98 & 96 & 92 & \cellcolor{rtdrop!62}0 & \cellcolor{rtdrop!62}0 & 77 & 85 & 24 & 93 & \cellcolor{rtdrop!9}84 & 97 & \cellcolor{rtdrop!4}82 & 99 & 58 \\
F5: Contact Shape Distortion & 66 & 97 & 96 & 93 & \cellcolor{rtdrop!7}83 & 56 & 77 & 85 & \cellcolor{rtdrop!5}23 & 92 & \cellcolor{rtdrop!9}85 & 98 & \cellcolor{rtdrop!19}61 & \cellcolor{rtdrop!7}88 & 59 \\
F6: Residual Imprint & 66 & \cellcolor{rtdrop!3}94 & 96 & 91 & 91 & 56 & 78 & 85 & \cellcolor{rtdrop!7}22 & 93 & 97 & 97 & 85 & \cellcolor{rtdrop!6}90 & 59 \\
F7: High-Load Saturation & 66 & 97 & 96 & 93 & \cellcolor{rtdrop!51}17 & \cellcolor{rtdrop!3}55 & 77 & 85 & \cellcolor{rtdrop!7}22 & 93 & \cellcolor{rtdrop!9}85 & 99 & \cellcolor{rtdrop!16}65 & \cellcolor{rtdrop!5}91 & \cellcolor{rtdrop!8}52 \\
\addlinespace[1.5pt]
T1: Fixed Latency & \cellcolor{rtdrop!3}65 & \cellcolor{rtdrop!4}93 & 97 & 92 & 91 & \cellcolor{rtdrop!3}55 & 78 & 85 & \cellcolor{rtdrop!7}22 & 93 & \cellcolor{rtdrop!4}92 & 98 & \cellcolor{rtdrop!25}52 & \cellcolor{rtdrop!9}85 & 58 \\
T2: Sample and Hold & 66 & \cellcolor{rtdrop!6}90 & 95 & 92 & 90 & \cellcolor{rtdrop!26}34 & 77 & 84 & 24 & 93 & 96 & 98 & \cellcolor{rtdrop!22}57 & \cellcolor{rtdrop!19}69 & \cellcolor{rtdrop!10}50 \\
T3: Cross-Sensor Skew & 67 & 97 & 96 & 91 & 91 & 56 & 78 & 84 & \cellcolor{rtdrop!12}20 & \cellcolor{rtdrop!8}82 & 97 & 97 & \cellcolor{rtdrop!30}45 & 97 & \cellcolor{rtdrop!3}57 \\
\addlinespace[1.5pt]
C1: Sensor Identity Swap & \cellcolor{rtdrop!3}65 & 96 & 95 & 91 & 92 & 56 & 78 & 85 & \cellcolor{rtdrop!5}23 & 92 & \cellcolor{rtdrop!4}93 & 98 & 87 & \cellcolor{rtdrop!16}74 & 58 \\
C2: Frame Misregistration & \cellcolor{rtdrop!3}65 & 96 & 97 & 92 & 90 & 57 & 77 & 85 & \cellcolor{rtdrop!7}22 & 93 & \cellcolor{rtdrop!9}85 & 97 & \cellcolor{rtdrop!9}75 & 96 & \cellcolor{rtdrop!8}52 \\
\bottomrule
\end{tabular*}
\end{table}

\paragraph{Small and large losses.}
Of the 194 conditions with a relative drop of at most 5\%, 90 come from the 112 conditions for $N_0$-TWAM. In 13 of the 29 model--task pairs, every individual fault produces a relative drop below 30\%. These pairs cover six tasks for $N_0$-TWAM, five for $N_0$-VTLA, and Insert Tube and Lift Can for FTP-1.

\subsection{Reliance Estimates and Sensitivity to Thresholds}
\label{supp:reliance}

For each model--task pair in Table~\ref{tab:supp_pairs}, we divide the loss under Stream Absence by its Clean success rate. We compute degradation from the same baseline, averaging over F2, F5--F7, T1--T3, C1, and C2. We calculate ranks from the success rates in Table~\ref{tab:task_fault_detail} before rounding the drops for display in Table~\ref{tab:supp_pairs}.

\paragraph{Sensitivity to group boundaries.}
Shifting the high-reliance threshold to 20\% or 40\% and the low-reliance threshold to 5\% or 15\% keeps the upper and lower means within 29--30\% and 6--9\%, respectively. The rank correlation in Section~\ref{sec:reliance} uses all pairs without grouping. Leaving out one model at a time gives correlations from 0.61 to 0.66.

\paragraph{Variation within groups.}
Five pairs in the highest group lose less than 12\% under the nine faults. They include ACT on Grasp Classify, Insert Tube, and Pull Out Key, and $N_0$-TWAM on Lift Can and Lift Bottle.

\clearpage
\begin{table}[H]
  \centering
  \caption{\textbf{Reliance and degradation of the 29 model--task pairs.} \textcolor{rtdimA}{\textbf{A1}} is the success rate (\%) under Stream Absence, \emph{Reliance} the corresponding relative drop (\%), and \emph{Degradation} the mean relative drop (\%) under the nine faults that keep the contact signal. Horizontal rules separate the three groups defined in Table~\ref{tab:reliance_groups}.}
  \label{tab:supp_pairs}
  \ReportTable{3.5}{1.00}
  \begin{tabular*}{\linewidth}{@{\extracolsep{\fill}}llcccc@{}}
    \toprule
    \textbf{Model} & \textbf{Task} & Clean & \textcolor{rtdimA}{\textbf{A1}} & Reliance & Degradation \\
    \midrule
    FTP-1 & Insert Hole & 64 & 0 & 100.0 & 79.3 \\
    ACT & Lift Bottle & 71 & 0 & 100.0 & 37.2 \\
    ACT & Lift Can & 29 & 0 & 100.0 & 37.2 \\
    $N_0$-TWAM & Lift Can & 93 & 0 & 100.0 & 11.9 \\
    ACT & Grasp Classify & 99 & 0 & 100.0 & 10.5 \\
    $N_0$-TWAM & Lift Bottle & 58 & 0 & 100.0 & 7.9 \\
    ACT & Insert Hole & 24 & 2 & 91.7 & 53.2 \\
    ACT & Insert Tube & 56 & 11 & 80.4 & 7.5 \\
    ACT & Pull Out Key & 46 & 12 & 73.9 & 4.8 \\
    ACT & Put Bottle in Shelf & 31 & 15 & 51.6 & 41.9 \\
    \midrule[.25pt]
    FTP-1 & Pull Out Key & 48 & 36 & 25.0 & 35.6 \\
    ACT & Insert HDMI & 28 & 22 & 21.4 & 29.4 \\
    $N_0$-VTLA & Pull Out Key & 99 & 80 & 19.2 & 11.9 \\
    $N_0$-TWAM & Insert HDMI & 68 & 58 & 14.7 & 3.3 \\
    FTP-1 & Put Bottle in Shelf & 47 & 42 & 10.6 & 34.5 \\
    \midrule[.25pt]
    $N_0$-TWAM & Put Bottle in Shelf & 87 & 79 & 9.2 & 2.7 \\
    $N_0$-VTLA & Insert Tube & 99 & 91 & 8.1 & 7.2 \\
    FTP-1 & Lift Bottle & 97 & 90 & 7.2 & 27.0 \\
    FTP-1 & Lift Can & 65 & 62 & 4.6 & 11.3 \\
    $N_0$-VTLA & Insert HDMI & 25 & 24 & 4.0 & 10.2 \\
    $N_0$-VTLA & Put Bottle in Shelf & 60 & 58 & 3.3 & 6.9 \\
    $N_0$-TWAM & Grasp Classify & 94 & 91 & 3.2 & 2.4 \\
    $N_0$-TWAM & Insert Tube & 98 & 95 & 3.1 & 2.2 \\
    FTP-1 & Insert Tube & 79 & 77 & 2.5 & 2.3 \\
    $N_0$-TWAM & Insert Hole & 99 & 97 & 2.0 & 3.7 \\
    $N_0$-VTLA & Grasp Classify & 100 & 98 & 2.0 & 2.2 \\
    $N_0$-VTLA & Lift Can & 88 & 87 & 1.1 & 23.6 \\
    $N_0$-VTLA & Insert Hole & 95 & 94 & 1.1 & 3.5 \\
    $N_0$-TWAM & Pull Out Key & 79 & 79 & 0.0 & 2.0 \\
    \bottomrule
  \end{tabular*}
\end{table}

\begin{table}[H]
\centering
\caption{\textbf{Reliance on touch and sensitivity to the nine faults that retain contact.} Groups are defined by the relative drop under Stream Absence (A1). The last column averages the nine-fault drop across the pairs in each group.}
\label{tab:reliance_groups}
\ReportTable{3.5}{1.09}
\begin{tabular*}{\linewidth}{@{\extracolsep{\fill}}lrr@{}}
\toprule
\textbf{Relative drop under A1} & \textbf{Model--task pairs} & \textbf{Mean drop under nine faults}\\
\midrule
Below 10\% & 14 & 7.6\%\\
10\% to below 30\% & 5 & 22.9\%\\
30\% or higher & 10 & 29.2\%\\
\bottomrule
\end{tabular*}
\end{table}

\paragraph{Small losses under removal.}
For $N_0$-VTLA, removing touch changes success by at most two percentage points on five of its seven tasks. On Grasp Classify it still succeeds in 98\% of episodes. On Lift Can the relative drop is only 1.1\% under A1, yet the average drop under the nine distortions reaches 23.6\%.

\par
\endgroup
\renewcommand{\runningtitle}{Appendices B and C\enspace /\enspace Detailed Results and Fault Visualizations}
\begingroup
\fontsize{10.5}{12.1}\selectfont
\setlength{\parskip}{2.4pt}
\titlespacing*{\section}{0pt}{13pt}{4pt}
\section{Fault Visualizations}
\label{supp:visualizations}

We show the 14 faults on all eight tasks, one task per figure (Figures~\ref{fig:supp_task_insert_hdmi}--\ref{fig:supp_task_put_bottle_in_shelf}); Figure~\ref{fig:recorded_fault_examples} shows them on one Lift Can episode. Each figure follows one recorded episode at nine time steps, from 0.2\,s after its start to its end or, if the fingers let go earlier, to the last time step in contact, and shows how the tactile image delivered to the model changes under each fault. The bar under the time marks the time steps at which the finger is in contact. The figures show the left finger; a right-finger image appears, with a tag, only under C1, where it replaces the left-finger image, and under T3, which delays the right finger only, where each cell shows it in front of the left-finger image. The tags of T1--T3 give the time at which the image was acquired.

\textbf{Offline replay.} Each scene row comes from a single fault-free episode. We replay the faults on its recorded tactile stream so that the contact events line up across rows. The closed-loop success rates in Appendix~\ref{supp:results} come from separate evaluations. For readability, F1 and F4 are shown at one of their settings (F1 at $3\times$ brightness), the offset of C2 grows from left to right up to the evaluated setting, and T1--T3 use a delay of one column and a hold of three columns. The evaluated settings are listed in Table~\ref{tab:supp_settings}.

\par\endgroup
\makeatletter
\setlength{\@fptop}{15mm}
\makeatother
\newcommand{\rtsupptaskfigure}[3]{%
  \begin{figure}[p]
    \captionsetup{skip=12pt}
    \pdfbookmark[2]{#2}{replay.#1}
    \centering
    \includegraphics[width=\linewidth]{figures/supp_task_#1.pdf}
    \caption{\textbf{The 14 faults on #2.} #3}
    \label{fig:supp_task_#1}
  \end{figure}}
\newcommand{\rtsupptaskfigures}{%
  \rtsupptaskfigure{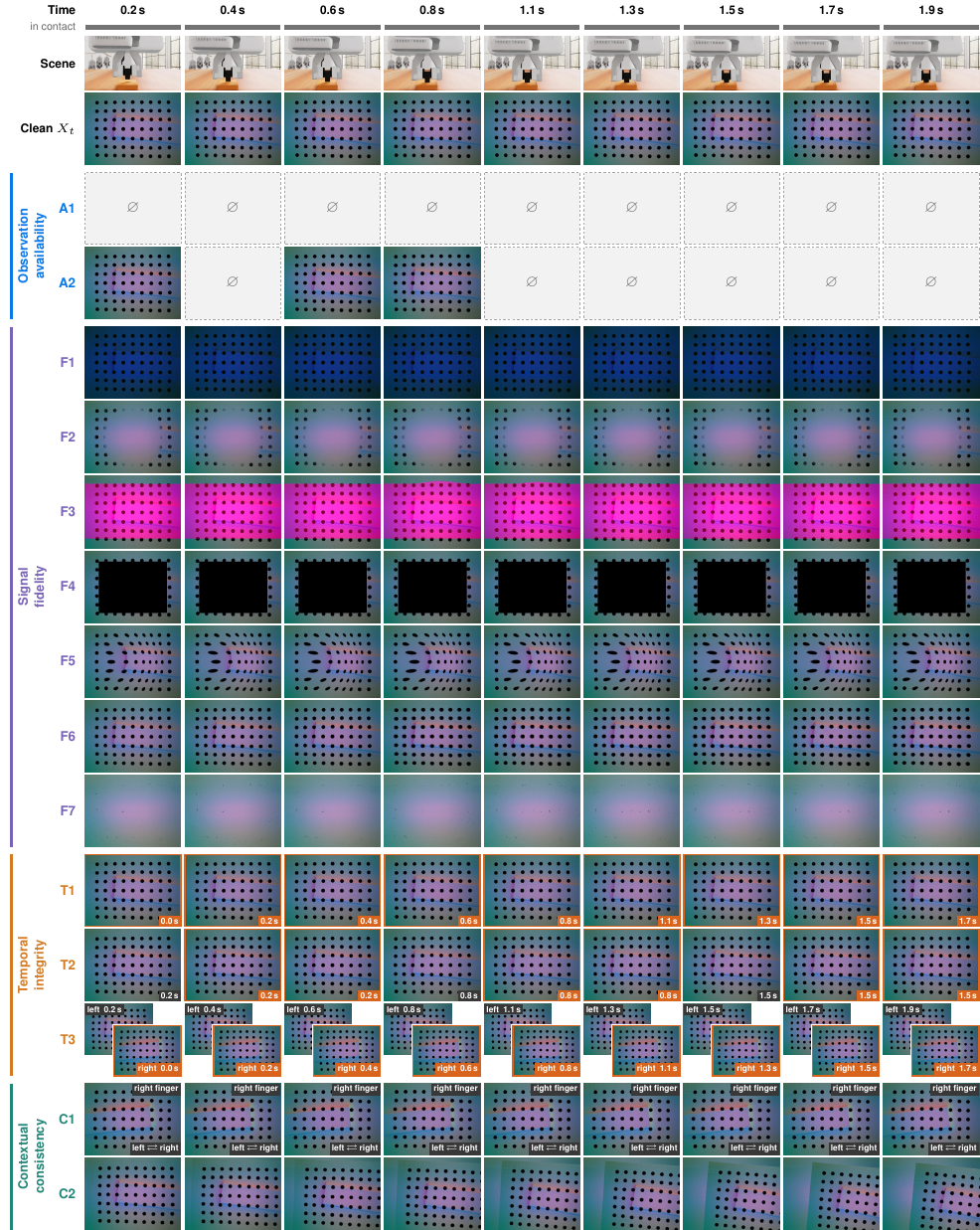}{Insert HDMI}{%
    The nine columns follow one recorded insertion. Each column aligns the scene and the clean left-finger image with offline replays of the 14 faults. The bar above the scene marks contact at all nine sampled times. Stream Absence (A1) removes every image, while Frame Erasure (A2) leaves the images at 0.2, 0.6, and 0.8\,s. The symbol $\varnothing$ marks a missing image, an orange border marks an earlier frame, and the label ``right'' identifies the right finger.}%
  \rtsupptaskfigure{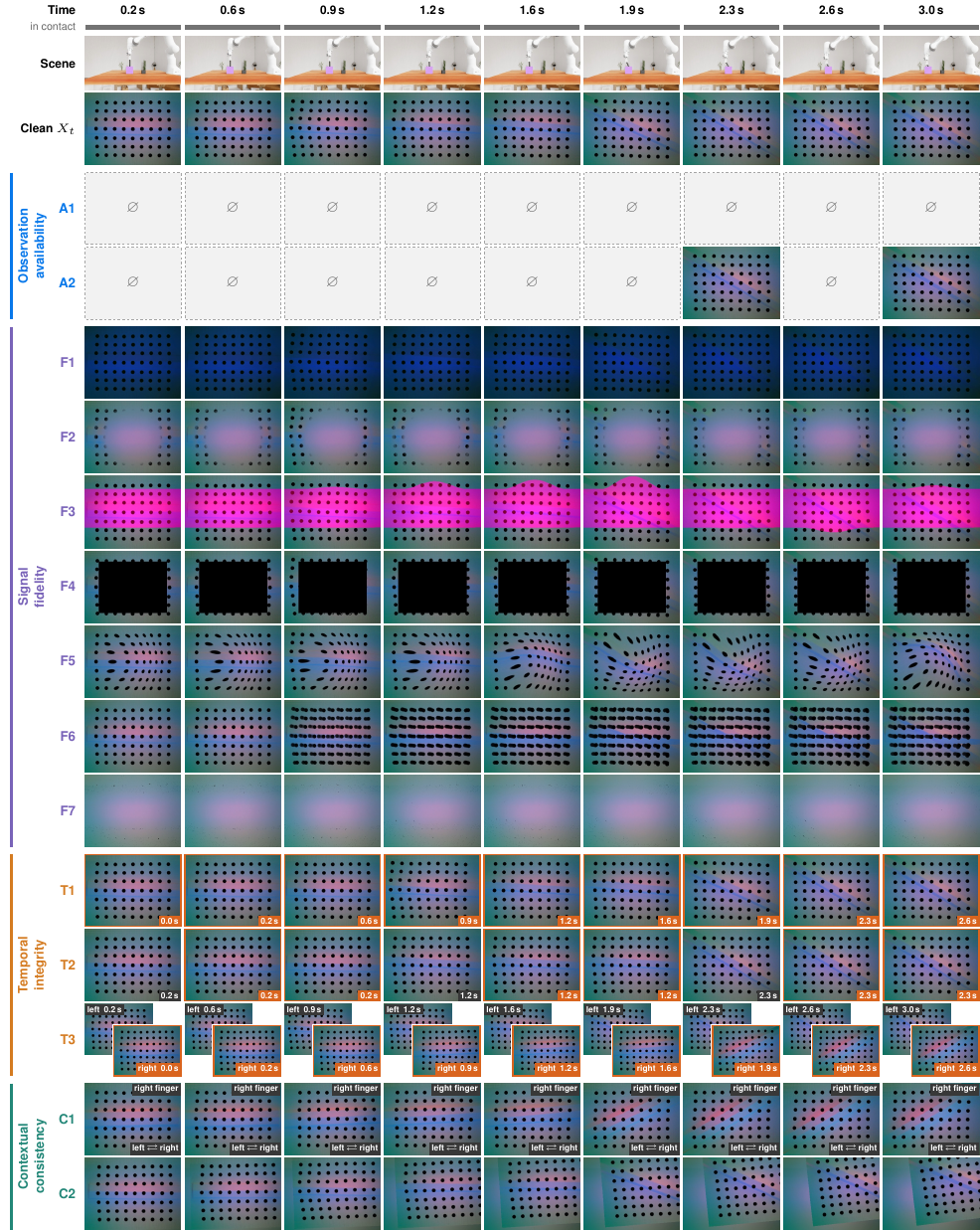}{Insert Hole}{%
    As the gripper adjusts the tube, the contact band in the Clean row changes from nearly horizontal at 1.6\,s to diagonal at 1.9\,s. In the 1.9\,s column, T1 and T2 still show a nearly horizontal band, but the acquisition times differ. Fixed Latency (T1) delivers the 1.6\,s frame, while Sample and Hold (T2) repeats the 1.2\,s frame. At 2.3\,s in the replay, T1 shows the tilt recorded at 1.9\,s and T2 updates to the current image.}%
  \rtsupptaskfigure{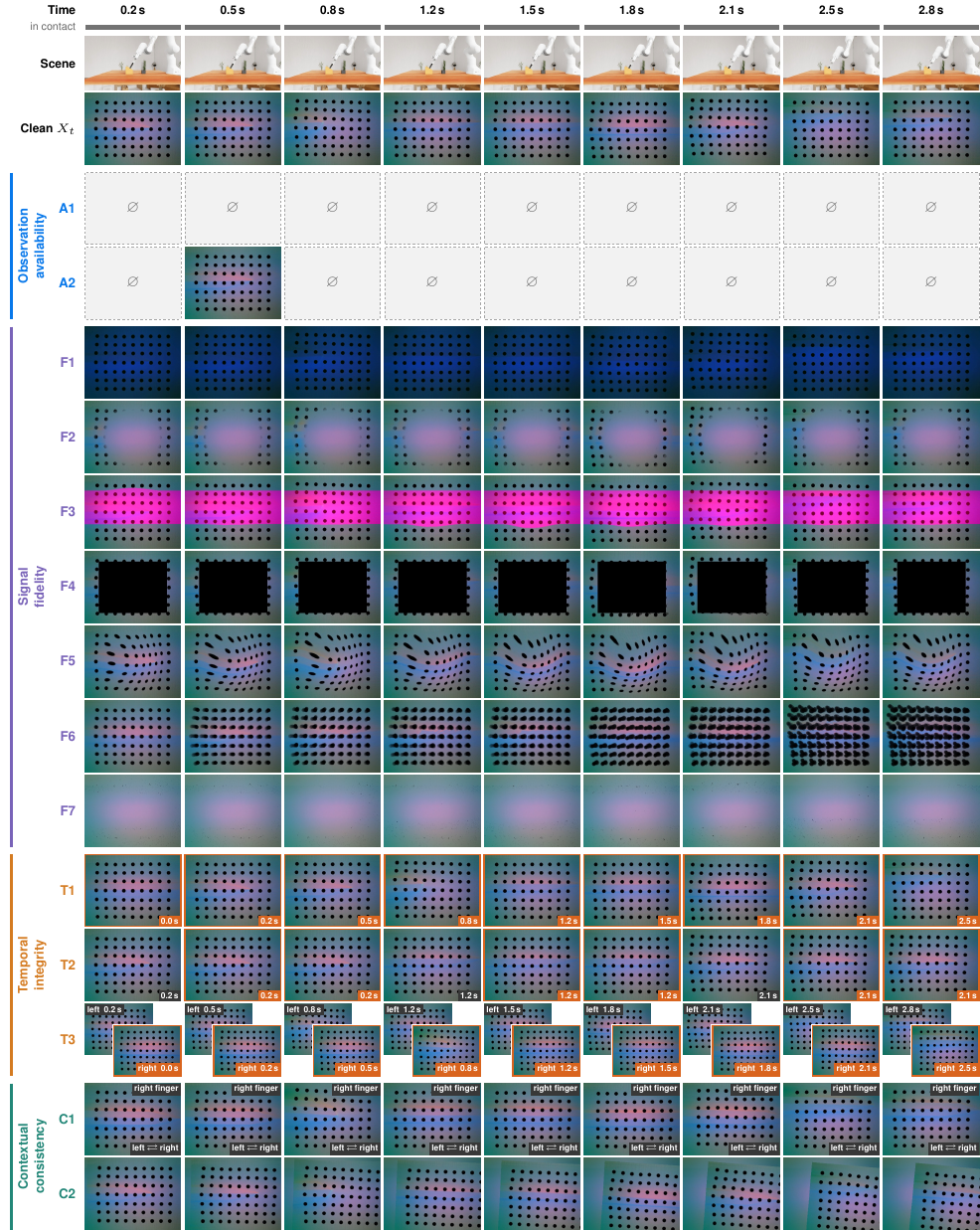}{Insert Tube}{%
    At 1.5\,s, a narrow horizontal contact band crosses the marker grid in the clean left-finger image. In the replay, Spatial Sensitivity Attenuation (F2) makes the central dots fade into the no-contact background. A Local Nonresponsive Patch (F4) covers the center with a black rectangle. The outer dots remain visible in both cases. Under Contact Shape Distortion (F5), the band and the surrounding rows of dots bend together.}%
  \rtsupptaskfigure{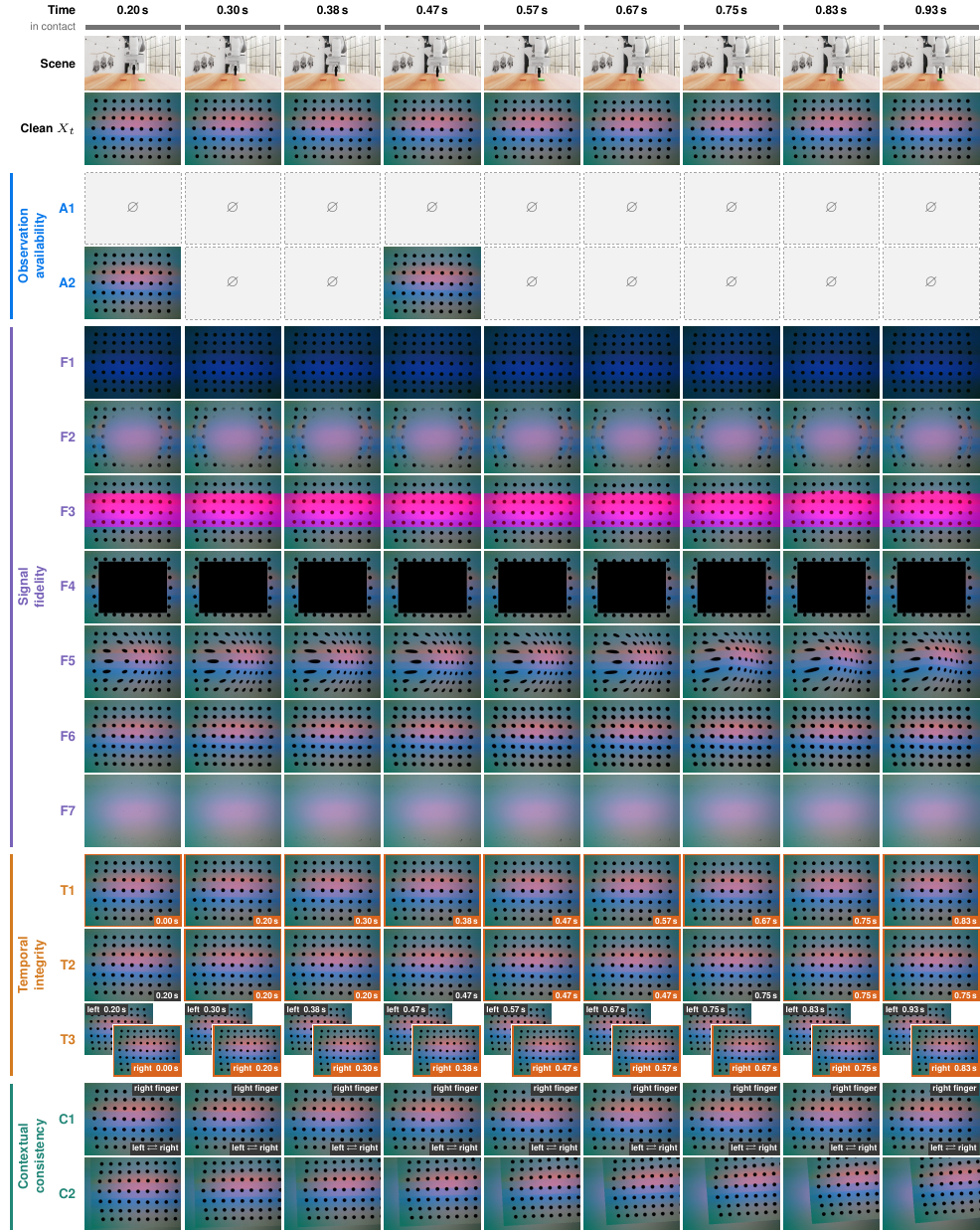}{Grasp Classify}{%
    The task requires distinguishing two visually similar objects by surface texture. At 0.57\,s, the Clean row shows individual markers across the contact region. Global Response Drift (F1) darkens the entire image, even with the $3\times$ brightness adjustment used here for display. Under F3, individual dots remain visible through the magenta stripe. High-Load Saturation (F7) leaves a broad patch in which the individual markers are difficult to distinguish.}%
  \rtsupptaskfigure{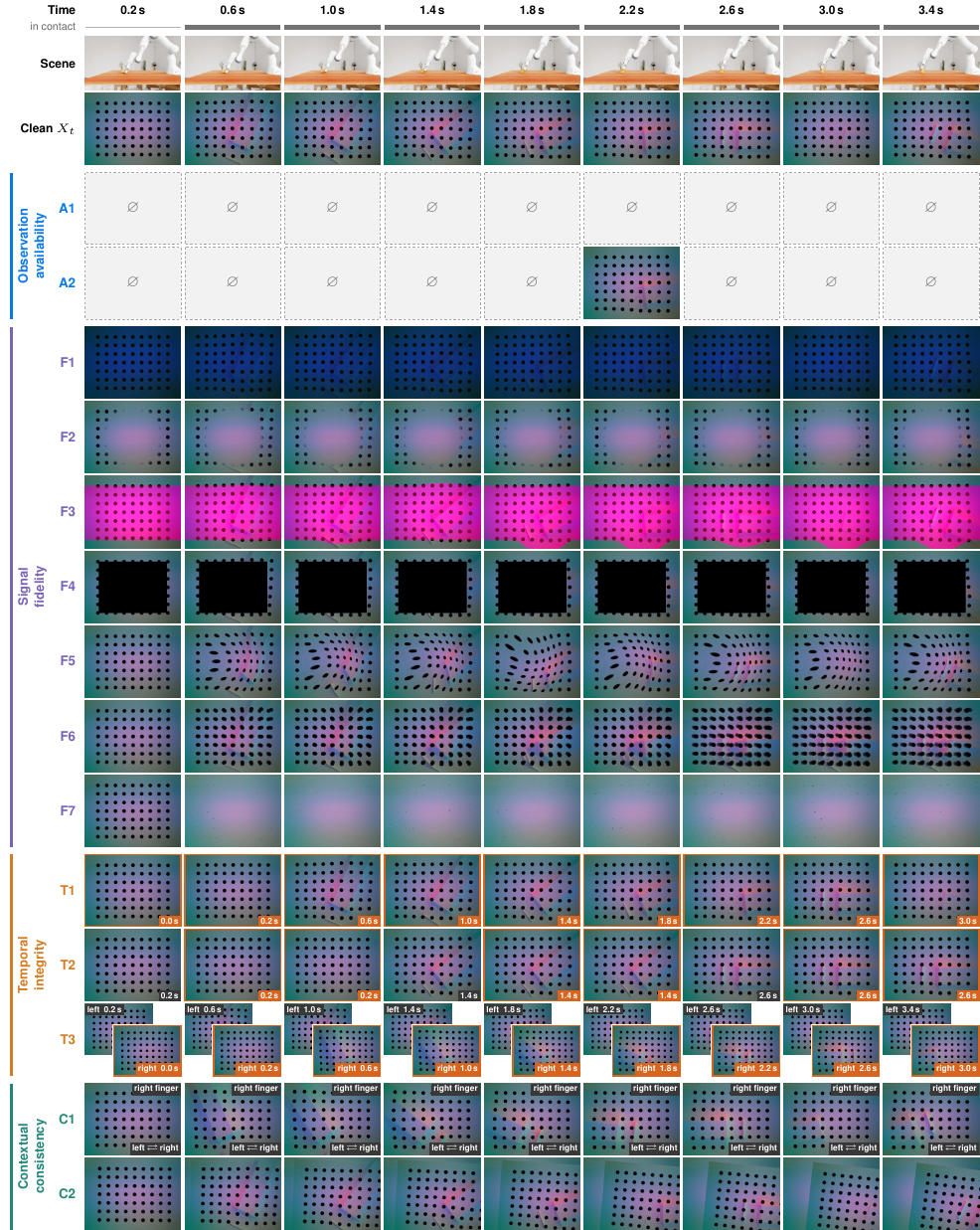}{Lift Can}{%
    The first column marked in contact is at 0.6\,s. The clean marker grid has already deformed around the can, but both T1 and T2 still show the regular grid recorded at 0.2\,s. At 1.0\,s, Fixed Latency (T1) delivers the first displayed contact image, while Sample and Hold (T2) continues to show the pre-contact frame. T2 next updates at 1.4\,s, skipping the two intervening contact images in this replay.}%
  \rtsupptaskfigure{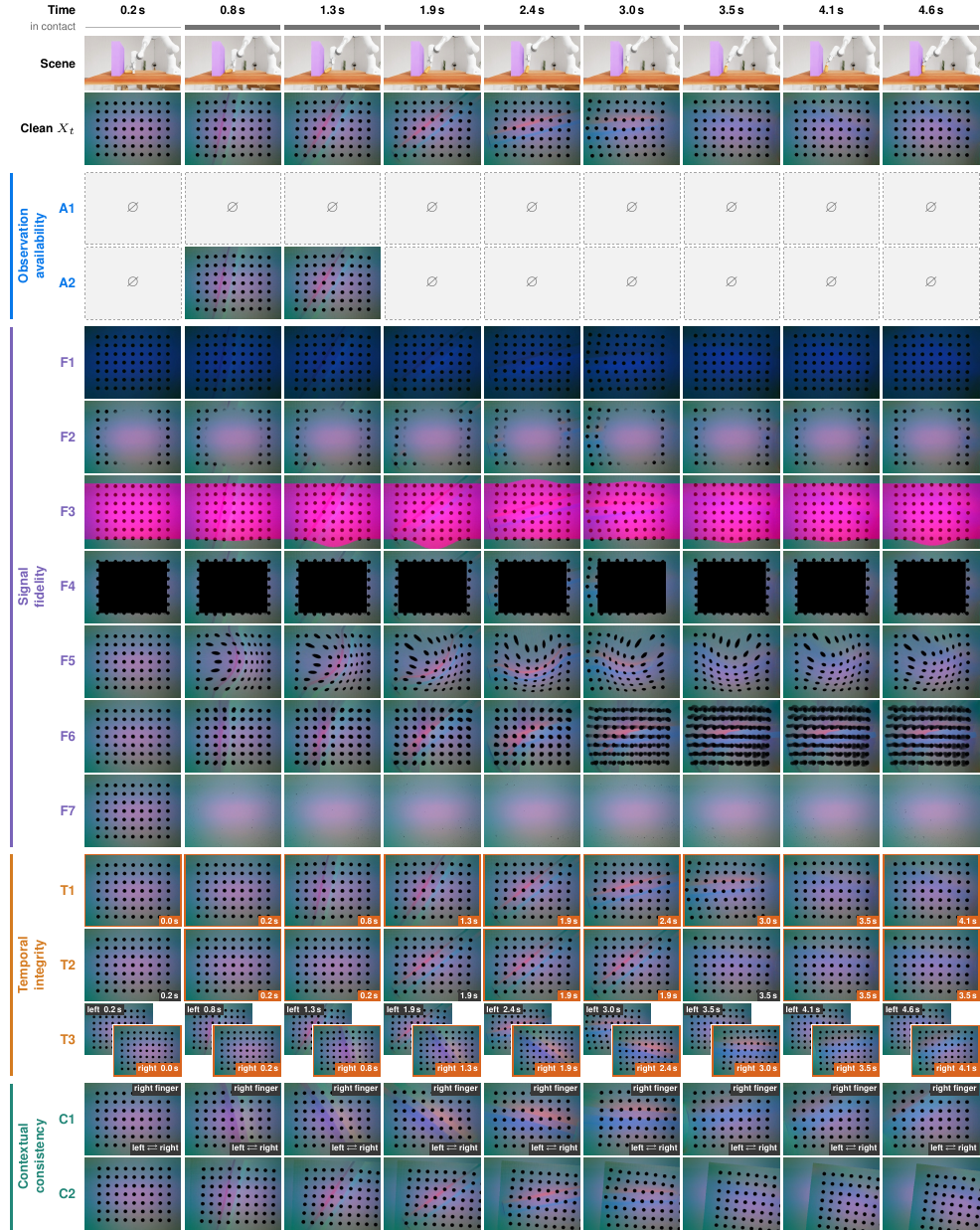}{Lift Bottle}{%
    The contact band in the Clean row turns from nearly vertical at 0.8\,s to nearly horizontal at 2.4\,s. By 3.5\,s the band has faded and the individual markers are again distinct. In the same column, Residual Imprint (F6) retains traces of earlier marker positions. Neighboring dots merge into dark horizontal bands that remain visible through 4.6\,s. The two rows follow the same recorded motion of the bottle.}%
  \rtsupptaskfigure{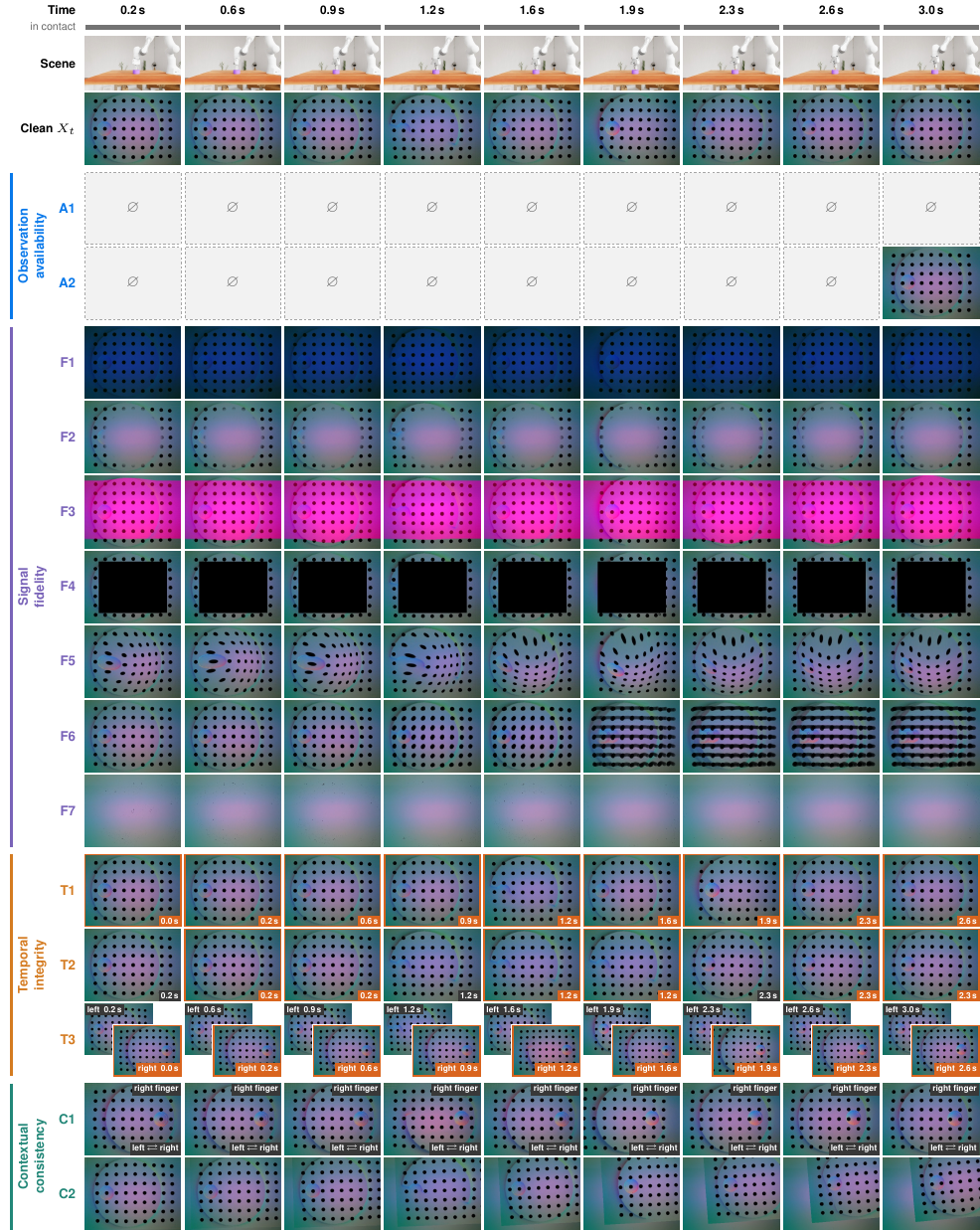}{Pull Out Key}{%
    The contact bar spans all nine sampled times, yet Frame Erasure (A2) delivers only the last of the nine images, at 3.0\,s. Cross-Sensor Skew (T3) preserves both views but pairs images acquired at different times. In the 1.9\,s column, the left image shows the circular feature near the left edge of the Clean frame. The orange-bordered right image in front of it comes from 1.6\,s, one displayed step earlier.}%
  \rtsupptaskfigure{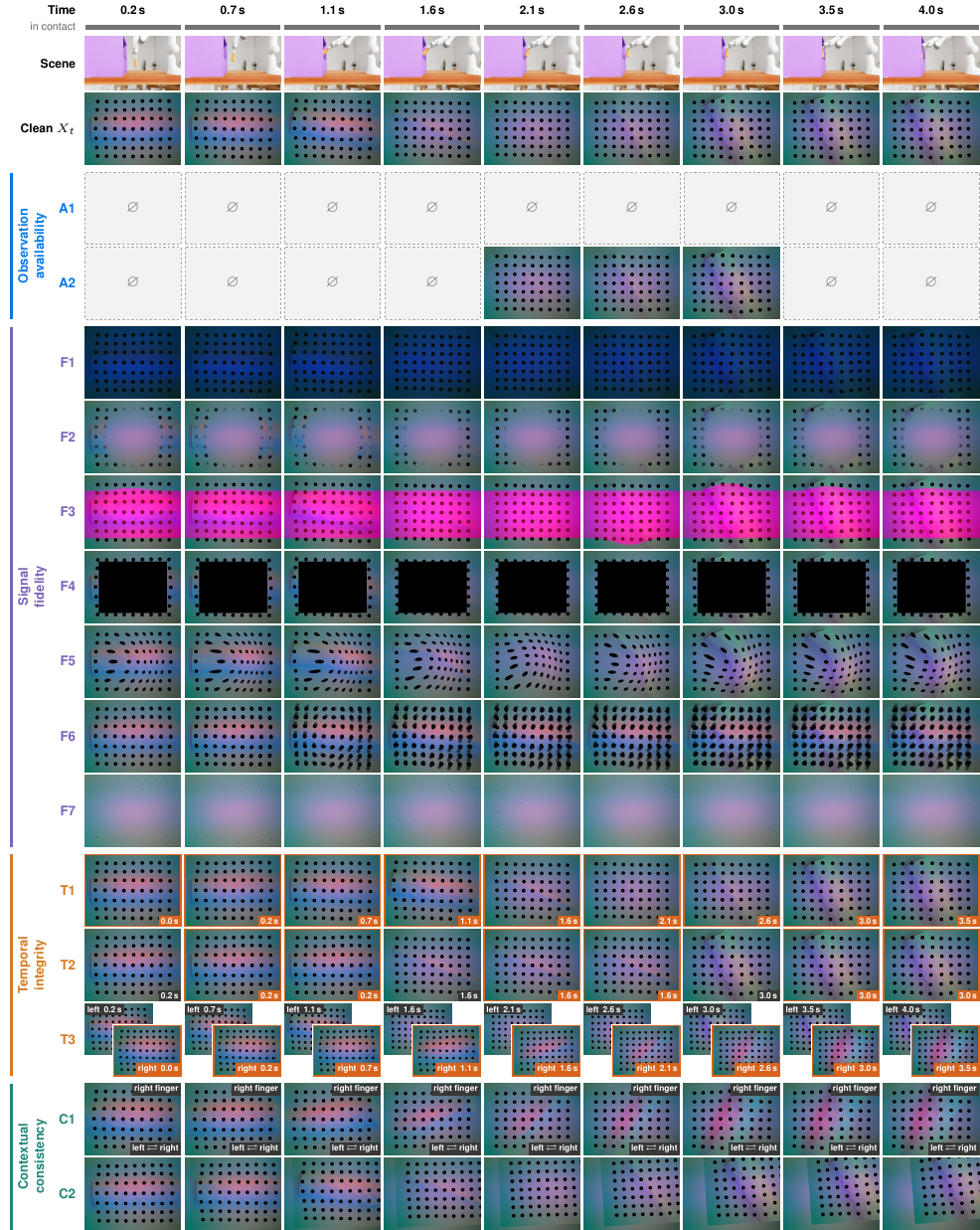}{Put Bottle in Shelf}{%
    As the bottle approaches the shelf, the horizontal band visible at 0.7\,s gives way to a steeply inclined streak in the clean left-finger image. At 3.5\,s, Sensor Identity Swap (C1) substitutes the right finger's view, where the streak slopes in the opposite direction. Frame Misregistration (C2) retains the left finger's view but shifts and rotates the entire grid, leaving a strip without markers along the left edge.}%
}

\clearpage
\renewcommand{\runningtitle}{Appendix C\enspace /\enspace Fault Visualizations}
\rtsupptaskfigures
\clearpage
\end{document}